\documentclass{article}

\PassOptionsToPackage{numbers, compress}{natbib}

\usepackage[main, final]{neurips_2026}

\usepackage{todonotes}

\usepackage{amsmath,amsfonts,bm}

\def\eqref#1{equation~\ref{#1}}

\def\1{\bm{1}}

\DeclareMathAlphabet{\mathsfit}{\encodingdefault}{\sfdefault}{m}{sl}
\SetMathAlphabet{\mathsfit}{bold}{\encodingdefault}{\sfdefault}{bx}{n}

\DeclareMathOperator*{\argmax}{arg\,max}
\DeclareMathOperator*{\argmin}{arg\,min}

\usepackage{url}            

\usepackage[utf8]{inputenc} 
\usepackage[T1]{fontenc}    
\usepackage{hyperref}       
\usepackage{url}            
\usepackage{booktabs}       
\usepackage{amsfonts}       
\usepackage{nicefrac}       
\usepackage{microtype}      
\usepackage{xcolor}         
\usepackage{dsfont}
\usepackage{wrapfig}
\usepackage{bm}

\usepackage{amsfonts} 
\usepackage{amsmath}
\usepackage{mathtools}

\usepackage{nicefrac}       
\usepackage{microtype}      
\usepackage{wrapfig}      
\usepackage{graphicx}
\usepackage{xcolor}         
\usepackage{amsmath,amssymb}
\usepackage{algorithm}
\usepackage{algorithmic}
\usepackage{amsthm}

\newtheorem{theorem}{Theorem}

\newtheorem{remark}{Remark}

\title{Online Active Testing: Adaptive Importance Sampling for Unbiased Risk Estimation in Data Streams}

\author{%
  Hugo Schmutz \\
    Aix-Marseille University,\\CNRS, LIS, Marseille, France\\
  \texttt{hugo.schmutz@lis-lab.fr} \\
   \And
   Hachem Kadri \\
    Aix-Marseille University,\\CNRS, LIS, Marseille, France\\
   \texttt{hachem.kadri@lis-lab.fr} \\
  \AND
   Thierry Artières \\
   École Centrale Méditerranée\\
    Aix-Marseille University,\\CNRS, LIS, Marseille, France\\
    \texttt{thierry.artieres@lis-lab.fr} \\
}

\begin{document}

\maketitle

\begin{abstract}
  We address the problem of evaluating machine learning models under a limited labelling budget in streaming environments, where data arrive sequentially. This setting is particularly critical for embedded and continuously deployed systems, such as autonomous driving or computer-aided diagnosis, where models must reliably assess their own performance online. We focus on a constrained online setting, where labelling decisions must be made immediately, and data cannot be stored. We introduce an \emph{online active testing} (OAT) framework based on an adaptive importance sampling estimator that provides unbiased risk estimation for both regression and classification tasks. While importance sampling has been extensively studied in pool-based settings, we establish novel theoretical ground for the fully online setting, including deviation bounds and consistency guarantees. We derive an optimal sampling strategy in order to minimise the estimator's variance, which is driven by the expected second moment of the loss. This strategy is expressed for common loss functions, including mean squared error, mean absolute error, 0–1 loss, and log-loss, and analysed from a statistical perspective. We empirically demonstrate the effectiveness of OAT on synthetic benchmarks, deep learning tasks, and a real-world application involving the evaluation of machine learning models for molecular simulations, where data are generated sequentially and labels require expensive quantum chemistry computations, showing improved efficiency and reliable performance estimation under limited labelling budgets. In particular, on the real-world task, OAT requires only $\sim$35\% of labels to match the accuracy of a naïve uniform baseline, compared to $\sim$20\% for an oracle method that has access to the labels.
\end{abstract}

\section{Introduction}
While unlabelled data are typically abundant, obtaining labels can be costly. In many scientific fields, assigning a single label may require specialised expertise or weeks of laboratory work or computation \citep{bispo2025melts}. Moreover, some labels are more informative than others, suggesting that examples should be selected strategically under limited budgets. For instance, in autonomous driving, much of the data is redundant, so labelling most of it yields little performance gain. Depending on data availability, two scenarios arise: (1) in the \emph{pool-based} setting, the learner can select samples from a large unlabelled pool; (2) in the \emph{online} (or \emph{stream-based}) setting, data arrive sequentially, and the learner must decide whether to query or discard it. This setup reflects real-world constraints, where decisions must be made without access to future data, and is relevant in applications such as manufacturing, fraud detection, clinical monitoring, and streaming perception systems \citep{cacciarelli2024active}. This need for sequential decision-making is especially critical in embedded and continuously deployed systems, such as autonomous vehicles \citep{sonko2024comprehensive} and computer-aided diagnosis models \citep{petrick2013evaluation}. These systems operate in dynamic environments where data distributions evolve. As a result, models must learn efficiently while continuously evaluating their performance as new data arrive. Without reliable and up-to-date estimates, systems cannot detect degradation, adapt to shifts, or ensure safety and reliability.

While much work has focused on selecting training data \citep{atlas1989training,settles2009active}, efficiently evaluating models under limited labelling budgets has received comparatively little attention \citep{lowell2019practical}. In controlled research environments, evaluation often assumes access to large labelled test sets, which is unrealistic when test labels are as costly as training labels. Practitioners must therefore evaluate and compare models without exhaustive ground truth. In fact, evaluation is a key bottleneck for deploying active learning in real-world applications \citep{luth2023navigating}. Poor evaluation can obscure issues such as the \emph{cold start problem}, where active learning initially degrades performance \citep{bengar2021reducing,gao2020consistency,mittal2019parting}. Furthermore, selecting test points based on model or training data information introduces sample-selection bias \citep{mackay1992information,dasgupta2008hierarchical}. For example, querying only uncertain points \citep{houlsby2011bayesian} inflates estimated test loss, and this bias can impair model comparison and hyperparameter tuning. While such bias is often tolerable in training, it is far more harmful in evaluation \citep{farquhar2021on}. To address this, \emph{active testing} has been proposed to select which test examples to label for model selection and performance estimation. While pool-based active testing has been widely studied \citep{sawade2010active,kossen2021active,kossen2022active,pmlr-v151-mukherjee22a}, the online setting remains largely unexplored. Existing stream-based works mainly focus on model selection \citep{karimi2021online,liu2022contextual,kassraie2023anytime}.

\textbf{Main contributions} In this work, we introduce an \emph{online active testing (OAT)} framework that selects test points on the fly to produce accurate and reliable estimates of model performance under a limited labelling budget. OAT is designed for a practically motivated yet largely unexplored setting where test examples must be selected and labelled sequentially, without storage, to estimate model performance under labelling constraints (Section \ref{sec:setting}). We propose an adaptive importance sampling estimator that provides unbiased risk estimation, and establish a novel theoretical ground for the fully online setting. We derive non-asymptotic deviation bounds for the estimator, characterise its variance (Section \ref{sec:theory}), and minimise the anticipated variance under the labelling budget, yielding an optimal active sampling strategy based on the expected second moment of the loss. We characterise this strategy for several standard losses and analyse their statistical properties (Section \ref{sec:opt_strat}). In practice, these sampling strategies rely on surrogate models. Building on \cite{kossen2021active} observations, we propose lightweight surrogates suitable for online deployment while achieving high fidelity and diversity. Finally, we empirically validate our approach for both regression and classification on synthetic data, deep learning benchmarks, and a real-world application in molecular modelling, demonstrating efficient and reliable performance estimation under limited labelling budgets (Section \ref{sec:exp}). In particular, for the real-world application, OAT achieves the same estimation accuracy as uniform sampling using only 35\% of the labels, compared with 20\% for a label-aware oracle, which demonstrates that OAT can significantly reduce evaluation cost.

\section{Related work}

Online active testing aims to estimate model performance on a data stream while minimising labelling costs. This task lies at the intersection of active evaluation, unbiased and online active learning. More marginally, it relates to stream sampling methods such as reservoir and sliding-window sampling, which control variance under memory constraints \citep{cohen2009stream,duffield2005learn,jayaram2022truly}

\textbf{Active testing and model evaluation}
Active testing aims to estimate model performance using as few labelled examples as possible, rather than improving the model itself. Early work relied on self-normalised importance sampling \citep{mcbook}, leading to foundational methods for active risk estimation \citep{sawade2010active, sawade2010factive, sawade2012active, sawade2013active}, later extended to joint training and testing \citep{yu2023actively}. These methods are typically consistent but not unbiased. Later work introduced stratified and budget-aware sampling schemes for large-scale evaluation \citep{bennett2010online,druck2011toward,katariya2012active,kumar2018classifier}.  More recent methods propose unbiased pool-based estimators using adaptive importance sampling \citep{kossen2021active}, as well as Bayesian approaches for evaluation and model selection \citep{ji2021active,okanovic2025all,kay2025consensus}. \citet{kossen2022active} proposed to directly learn a model to predict the risk over an unlabelled dataset, while \citet{zrnicASI} proposed an unbiased estimator leveraging both labelled and unlabelled samples. However, these methods assume access to a static data pool.

\textbf{Connection to active learning: unbiased active learning and data streams}
Active learning aims to improve models but suffers from selection bias when queried samples differ from the data distribution. Importance-weighted approaches mitigate this issue \citep{beygelzimer2009importance}, including UPAL and related optimal sampling strategies \citep{ganti2012upal,pmlr-v108-imberg20a}. These ideas are closely related to evaluation under biased sampling, which requires unbiased estimators or principled corrections.  In streaming settings, only a few works address active learning with self-normalised importance sampling \citep{chu2011unbiased}, which is consistent but not unbiased. Stream-based active learning considers sequential data arrival and immediate querying decisions, making it challenging under distribution shift or non-stationarity \citep{cacciarelli2024active}. Existing approaches remain limited, with few addressing online or drifting streams \citep{shan2019online,liu2021online}.

\section{Online active testing setting}
\label{sec:setting}
We consider the problem of estimating the risk of a fixed model from a stream of unlabelled data, where labels are queried sequentially under a limited budget. We first present the setting of active testing, then detail the online setting.

\subsection{Active testing objective: estimation of the risk}
Let $p(x,y)$ be an unknown data-generating distribution over $\mathcal{X}\times\mathcal{Y}$. Our goal is to estimate an evaluation statistic of a pre-trained model $f_\theta:\mathcal{X}\to\mathcal{Y}$ using as few labels as possible. Evaluation statistics can be expressed as a risk $\mathcal{R}(\theta)=\mathbb{E}_{(x,y)\sim p}[L(\theta;x,y)]$ for an arbitrary loss function $L$. The model, $f_\theta$, is fixed during the testing procedure, and no assumptions about the form of the model are made (parametric or non-parametric, stochastic or deterministic), but its predictions may be used for sampling test points. This framework applies to any supervised task, with $L$ covering metrics such as accuracy, mean squared error, or log-likelihood.

\subsection{Online active testing (OAT) setting}
In the OAT setting, we observe an unlabelled sequence $(x_t)_{t \geq 1}$ drawn i.i.d. from the marginal $p(x)$. At each time step $t$, a label $y_t \sim p(y\mid x_t)$ exists, but remains unobserved unless explicitly queried. Formally, we consider a stream of pairs $\{(x_t, y_t) \sim p(x,y)\}_{t \ge 1}$ where only $x_t$ is always observed. The learner decides whether to query $y_t$. In this article, we deliberately consider a
restrictive but practically motivated setting, where the unselected data are never reconsidered.

For each sample $x_t$, we define a selection probability $\beta(x_t)\in[0,1]$ and draw $r_t\sim\mathcal{B}(\beta_t)$ to decide whether to query $y_t$. We denote $\tilde{y}_t=r_t\odot y_t$ (following common notation \citep{le2020linear,pmlr-v202-sportisse23a}), where $\tilde{y}_t=y_t$ if $r_t=1$ and $\tilde{y}_t=NA$ (Not Available) otherwise. The loss is only observed when $r_t=1$, and by slight abuse of notation, we write $L(\theta; x_t, \tilde{y}_t)=L(\theta; x_t, y_t)$.

Importantly, the selection probability $\beta$ is allowed to be \emph{adaptive}, meaning it may depend on past observations, therefore $\beta(x_t)$ really denotes  $\beta(x_t\mid \{(x_\tau,r_\tau,\tilde{y}_\tau)\}_{\tau=1}^{t-1})$. For simplicity, we note $\beta_t=\beta(x_t)$ and assume $\beta_t$ is $\mathcal{F}_{t-1}\cup\sigma(x_t)$ measurable, where $\mathcal{F}_{t-1}$ is the $\sigma$-algebra generated by all random variables up to time $t-1$ ($\mathcal{F}_t = \sigma(x_1, r_1, \tilde{y}_1, \dots, x_t, r_t, \tilde{y}_t)$). Finally, the joint distribution of the active sampling process up to time $T$ can be factorised as $$p(\{x_t,y_t,r_t\}_{t=1}^T) = \Pi_{i=1}^Tp(x_t)p(y_t|x_t)p(r_t|x_t,\mathcal{F}_{t-1})= \Pi_{i=1}^Tp(x_t)p(y_t|x_t),$$ with $p(r_t|x_t,\mathcal{F}_{t-1})=\beta_t^{r_t}(1-\beta_t)^{1-r_t}$.  As a result of this adaptive sampling mechanism, the distribution of the selected data differs from the marginal distribution $p(x)$, and the sequence $(x_t, y_t, r_t)$ is no longer independent across time.

\textbf{Stopping criteria} In online active testing, labels are acquired sequentially as data arrive, raising the question of when to stop the acquisition process. We consider two standard stopping criteria: (1) Fixed stream horizon: stop after observing a total of $T$ unlabelled samples $\{x_t\}_{t=1}^T$ from the stream. The number of queried labels, $n_T$, is then a random variable. To control the labelling cost, we design the selection strategy to satisfy the budget constraint $\mathbb{E}[n_T] \leq n_B$, where $n_B$ is the target labelling budget. In practice, this budget can be enforced tightly or even met exactly. (2) Fixed labelling budget: stop once $n_B$ labels have been collected. The number of observed samples, $T$, is then a random variable. While this guarantees that the labelling budget is exactly met, it introduces a key limitation: because the stopping time depends on the selection process, it is generally not possible to construct an unbiased estimator of the risk. \citet{chu2011unbiased} (in the context of online active learning) and \citet{sawade2010active} (in the context of pool-based active testing) proposed a self-normalised importance sampling estimator that is consistent but not unbiased.

The objective of this work is to build a ``good'' estimator of the risk $\mathcal{R}(\theta)$. By ``good'', we mean estimators that are unbiased and that achieve reduced variance through the adaptive importance sampling process $\beta$. Therefore, we focus on the first stopping criterion (after $T$ points seen) to design an unbiased estimator. For variance reduction, we consider as a reference point the naïve uniform baseline that selects points uniformly at random from the stream.

\section{Stream-based active testing via adaptive importance sampling}
\label{sec:theory}
We now focus on the setting where the stopping criterion is the number of observed samples $T$. Let $n_T$ denote the (random) number of queried labels up to time $T$, and assume a budget constraint $\mathbb{E}[n_T] \leq n_B$. At each time step $t$, upon observing $x_t$, we decide whether to query its label according to a sampling probability $\beta_t = p(r_t = 1 \mid x_t, \mathcal{F}_{t-1})$, where $r_t \in \{0,1\}$ indicates whether the label is acquired. We define the adaptive importance sampling estimator of the risk as
\begin{equation}
    \label{eq:estimator}
    \mathcal{R}_T(\theta)=\frac{1}{T}\sum_{t=1}^T\frac{p(x_t,y_t)}{p(x_t,y_t,r_t=1)}r_t \, L(\theta;x_t,\tilde{y}_t)=\frac{1}{T}\sum_{t=1}^T \frac{r_t}{\beta_t} \ell_t(\theta),
\end{equation}

where we used $p(x_t,y_t,r_t=1) = \beta_t \, p(x_t,y_t)$ and denoted $\ell_t(\theta) = L(\theta; x_t, \tilde{y}_t)$.

This estimator has been widely studied in pool-based active learning \citep{beygelzimer2009importance,ganti2012upal,pmlr-v108-imberg20a}, where the labelling budget can be enforced exactly by selecting one sample at each iteration. In contrast, in the online setting, time steps correspond to incoming unlabelled samples, and the number of queried labels $n_T$ is random. Despite this additional source of randomness, we will show that the estimator retains desirable statistical properties in the streaming setting, including unbiasedness and controlled variance and allows us to design adaptive sampling strategies that significantly reduce the variance of the risk estimate compared to the naïve uniform baseline ($\beta_t=n_B/T$) while respecting the labelling budget.

\subsection{An unbiased and consistent estimator for data stream}
We begin by establishing the unbiasedness of the proposed estimator, which is a classical property of adaptive importance sampling estimators \citep{mcbook,ganti2012upal}, which we recall here for completeness. Then, we establish new deviation bounds that prove the consistency of the estimator. For generality, we consider an arbitrary sequence of selection probabilities $\{\beta_t\}_{t=1}^T$.

\begin{theorem}\textbf{Unbiasedness}
    \label{th:unbiased}
    Let $T\geq1$. If $\beta_t>0$ for all $t\in [\![1,T]\!]$, then $\mathcal{R}_T(\theta)$ is unbiased: $$\mathbb{E}_{\mathcal{F}_{T}}[\mathcal{R}_T(\theta)]=\mathcal{R}(\theta).$$
\end{theorem}
This result shows that $\mathcal{R}_T(\theta)$ remains unbiased for \emph{any} adaptive selection strategy, provided that all selection probabilities are strictly positive (proof in Appendix \ref{appendix:proof_unbiased}). Intuitively, this condition ensures that the induced sampling distribution $\beta_t \cdot p$ has the same support as the data-generating distribution $p$, which is necessary for valid importance weighting \citep{mcbook}.

\begin{remark}
    The positivity condition on $\beta_t$ can be relaxed. It is sufficient that $\beta_t > 0$ when $\ell_t(\theta) \neq 0$. For example, when using the $0$–$1$ loss or mean squared error, only incorrectly predicted samples contribute to the risk, and therefore only those need to be assigned non-zero selection probabilities.
\end{remark}

Beyond unbiasedness, a desirable property for a ``good'' estimator is \emph{consistency}, ensuring convergence to the true risk, we prove it under mild conditions on the loss and the sampling strategy.

\begin{theorem}\textbf{Deviation and consistency:}
    \label{th:deviation}
    Assume that the loss function is non-negative and bounded, i.e., for all $(x,y) \sim p$, $0 \leq L(\theta; x,y) \leq M$ for some constant $M > 0$. Suppose further that there exists $\beta_{\min} > 0$ such that $\beta_t \geq \beta_{\min}$ for all $t \in [\![1,T]\!]$. Then, for any $\delta \in (0,1)$,
    \begin{equation*}
        P\left(|\mathcal{R}_T(\theta)-\mathcal{R}(\theta)|>\frac{M}{\beta_{min}}\sqrt{\frac{2\ln{(2/\delta)}}{T}}\right)\le\delta.
    \end{equation*}
\end{theorem}
\vspace{5pt}
This result provides a probability deviation bound, implying that $\mathcal{R}_T(\theta)$ converges to $\mathcal{R}(\theta)$ as $T \to \infty$. The proof follows by adapting the argument of \citet{beygelzimer2009importance}, originally developed for pool-based active learning with finite hypothesis classes and binary losses (see Appendix \ref{appendix:proof_deviation}). The boundedness assumption on $L$ is standard for deriving concentration inequalities of Hoeffding type. It can be relaxed to sub-Gaussian or finite-variance assumptions, yielding slightly weaker guarantees via Bernstein-type inequalities. The condition $\beta_t \geq \beta_{\min} > 0$ ensures that importance weights remain bounded, preventing variance explosion. In practice, this corresponds to enforcing a minimal level of exploration in the sampling strategy.

\subsection{Is \texorpdfstring{$\mathcal{R_T}$}{RT} an accurate risk estimate? Analysis of the variance}

Since our estimator relies on adaptive importance sampling, a central objective is to control, and ideally minimise, its variance. A lower-variance estimator yields more accurate risk estimates, which directly improves model selection and evaluation reliability. Following ideas similar to~\citet{kossen2021active}, we can derive an explicit expression for the variance.

\begin{theorem}\textbf{Variance expression:} Let $T > 0$, and assume $\beta_t > 0$ for all $t \in [\![1,T]\!]$. The variance of $\mathcal{R}_T(\theta)$ is given by
    \begin{equation}
        V_{\mathcal{F}_T}[\mathcal{R}_T(\theta)] =\frac{V_{x,y}[L(\theta;x,y)]}{T}+\frac{1}{T^2}\sum_{t=1}^T\mathbb{E}_{x_t,y_t, \mathcal{F}_{t-1}}\left[\frac{1-\beta_t}{\beta_t} L(\theta;x_t,y_t)^2\right].
    \end{equation}
    \label{th:variance}
\end{theorem}

The proof of this theorem is in Appendix \ref{appendix:proof_variance}. This decomposition highlights two distinct sources of variance. The first term corresponds to the variance of the standard Monte Carlo estimator obtained when all labels are observed. This is the minimal variance achievable with full information.  The second term captures the additional variance introduced by the active sampling process. It reflects the cost of observing only a subset of labels and depends explicitly on the sampling probabilities $\beta_t$.

\textbf{Uniform baseline and oracle} For comparison, we consider two reference strategies: (1) the baseline uniform strategy $\beta_t = n_B / T$. (2) the oracle strategy, which samples proportionally to the loss $\beta_t = n_B/T\cdot \ell_t(\theta)/\mathbb{E}[\ell_t(\theta)]$, known to be optimal in classical importance sampling \citep{cohen2009stream,chu2011unbiased,mcbook}~(but requires knowing $y_t$). The objective of an active sampling strategy is to improve over the uniform baseline and approach the oracle variance. These strategies respectively define upper and lower bounds for any valid active sampling strategy (achieving a variance lower than the uniform baseline). For further details, see Appendix \ref{appendix:proof_variance}.

\section{Actively sampling data points in a stream}
\label{sec:opt_strat}
In the previous sections, we established how to construct an unbiased estimator of the test risk from actively sampled data in a stream. We now turn to the design of \emph{sampling strategies} that make this estimator as efficient as possible. For a fixed labelling budget $n_B$, the key objective is to minimise the variance of the estimator. Our approach is to first derive an idealised optimal strategy, and then discuss how it can be approximated in practice.

\subsection{Optimal sampling strategy by minimising the anticipated variance}

Directly minimising the variance expression is challenging due to its dependence on the unknown sample distribution $p(x)$. To obtain tractable solutions, we instead consider the \emph{anticipated variance} \citep{isaki1982survey}, defined as the expected conditional variance of the estimator given the observed inputs, $\mathbb{E}_{y|x}[V[\mathcal{R}_T(\theta)|\mathcal{D}_{T}]]$, where $\mathcal{D}_{T}=\{x_1, \cdots, x_T\}$. This quantity measures the expected uncertainty of the estimator due to label randomness, given a fixed stream of inputs. In particular, we show in Appendix \ref{appendix:proof_optimal} that the optimisation of the anticipated variance under the budget constraint $\sum_{t=1}^T \beta_t = n_B$ yields the following optimal strategy.

\begin{theorem}[\textbf{Optimal sampling strategy}]
    Under the budget constraint $\sum_{t=1}^T \beta_t = n_B$, the optimal sampling probabilities with respect to the anticipated variance satisfy
    \begin{equation}
    \label{eq:beta_propto}
        \beta_t^*(x_t) \propto n_B/T\cdot\sqrt{\mathbb{E}_{y|x}[\ell_t(\theta)^2]}.
    \end{equation}
    \label{th:strat_opt}
\end{theorem}

This result shows that optimal sampling is proportional to the \emph{square root of the second moment of the loss}, rather than the expected loss (first moment) itself, as suggested in prior work \citep{chu2011unbiased,kossen2021active}. The second moment decomposes as $\mathbb{E}_{y|x}[\ell_t(\theta)^2] = V_{y|x}[\ell_t(\theta)] + \mathbb{E}_{y|x}[\ell_t(\theta)]^2$, revealing that the optimal strategy prioritises points with both large expected loss and high uncertainty in the loss. This Theorem is a simplification, as it ignores the constraint $\beta_t \in [0,1]$. The details of the exact solution, which clips the probabilities at 1 and redistributes the remaining budget, are derived in Appendix \ref{appendix:proof_optimal}. Simply clipping Equation \ref{eq:beta_propto} without redistributing is still valid, since the budget is respected in expectation, $\mathbb{E}[n_T]\leq n_B$, but it may sample fewer points than allowed and thus yield a higher variance. In practice, the two coincide unless a few configurations have an exceptionally large loss relative to the budget.

\textbf{Efficiency over naïve baseline and first-moment strategy}
The optimal strategy $\beta_t^*$ strictly improves over the uniform baseline and the first-moment strategy in terms of anticipated variance and label complexity for a fixed estimation accuracy, unless: (i) the second moments $\mathbb{E}_{y|x}[\ell_t(\theta)^2]$ are constant across all inputs for the uniform sampling; (ii) the square roots of the second moments are proportional to the first moments across all inputs. See Appendix \ref{appendix:proof_optimal} for a proof and more details. Improvement arises because $\beta_t^*$ adapts to the heterogeneity of the data through (i) the second moment of the loss compared to uniform sampling; (ii) high uncertainty in the loss compared to the first-moment strategy.

\textbf{Label complexity} We can quantify the efficiency gain of the proposed strategy relative to the naïve uniform baseline in terms of anticipated variance. Let $n_u$ denote the number of labels required by uniform sampling to achieve the same estimation accuracy (i.e. the same variance) as our method with budget $n_B$. Then, $
    n_B = n_u \cdot\frac{\left(\sum_{t=1}^T \sqrt{\mathbb{E}_{y|x}[\ell_{t}(\theta)^2]}\right)^2}{\sum_{t=1}^T \mathbb{E} _{y|x}[\ell_t(\theta)^2]} = n_u\cdot\rho_T.$
By Cauchy-Schwarz, $\rho_T \leq 1$, with equality only when all second moments are identical. In general, $\rho_T < 1$, implying that fewer labels are required compared to uniform sampling. 
\subsection{In practice: challenges of the online setting}
In our online setting, data arrive sequentially, one example at a time $x_t$, and the learner must immediately decide whether to query its label $y_t$ or discard it. The data are never reconsidered. This constraint fundamentally distinguishes the problem from the pool-based setting \citep{kossen2021active}. In particular, the optimal sampling strategy requires a normalisation constant that depends on all data, which cannot be computed exactly online and must therefore be approximated on the fly. Importantly, even if this approximation is imperfect, and thus the resulting sampling policy deviates from the optimal $\beta_t^*$, the risk estimator $\mathcal{R}_T$ remains unbiased, as unbiasedness only requires using the actual sampling probabilities in the importance weights.
A second challenge is that the optimal policy $\beta_t^*$ is intractable, as it depends on the unknown conditional distribution $y \mid x_t$. Following previous works \citep{kossen2021active,zrnicASI}, we introduce a surrogate model $\pi(y \mid x)$ to approximate the second moment of the loss, yielding to
\begin{equation}
    \label{eq:withsurrogate}
    \beta_t \propto n_B/T\cdot\sqrt{\mathbb{E}_{y_t|x_t\sim \pi}[\ell_t(\theta)^2]}.
\end{equation}

\begin{figure}[t]
\centering

\begin{minipage}[t]{0.53\linewidth}
\vspace{0pt}
\begin{algorithm}[H]
\caption{Online Active Testing }
\label{alg:oat}
\begin{algorithmic}[1]
\REQUIRE Model $f_\theta$, budget $n_B$, horizon $T$ and sampling strategy $\beta$, surrogate architecture $\pi$
\STATE Train surrogate model $\pi(y|x)$
\FOR{$t = 1$ to $T$}
    \STATE Observe unlabelled sample $x_t$
    \STATE Compute sampling probability $\beta_t = \beta(x_t)$ using $f_\theta$ and $\pi$ (e.g. with Eq. \ref{eq:beta_propto})
    \STATE Sample $r_t \sim \text{Bernoulli}(\beta_t)$
    
    \IF{$r_t = 1$}
        \STATE Query label $y_t$, compute loss $L(\theta; x_t, y_t)$
        \STATE Update surrogate model $\pi$ using $(x_t, y_t)$
    \ENDIF
\ENDFOR
\RETURN $\mathcal{R}_T$ (Equation \ref{eq:estimator})
\end{algorithmic}
\end{algorithm}
\end{minipage}
\hfill
\begin{minipage}[t]{0.45\linewidth}
    \vspace{0pt}
    \centering
    \includegraphics[width=0.7\linewidth]{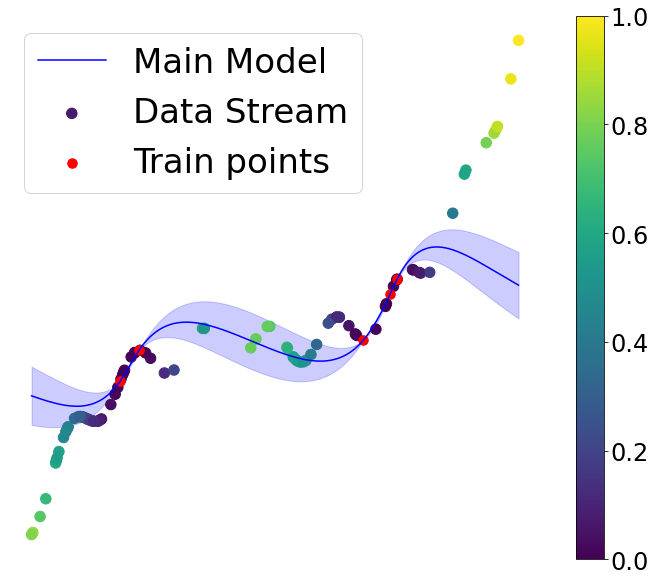}
    \caption{Illustration of second-moment active selection. A Gaussian Process is trained on the red points, while the remaining points correspond to the data stream. Colours indicate the selection probability under $\beta_t^*$ with a Gaussian Process used as a surrogate model.}
    \label{fig:selection_illustration}
\end{minipage}
\vspace{-10pt}
\end{figure}
The surrogate $\pi$ is updated adaptively during the stream using the queried samples, progressively improving its approximation of $y \mid x$. The normalisation constant is estimated online by evaluating $\sqrt{\mathbb{E}_{y|x}[\ell_t(\theta)^2]}$ on incoming samples. Early in the stream, the strategy behaves close to uniform sampling, and gradually converges toward the optimal policy by refinement of the normalising constant. Importantly, because the strategy is adaptive, the normalisation constant evolves over time. We propose in Algorithm \ref{alg:oat} the pseudo-code of the method and in Figure \ref{fig:selection_illustration} an illustration of the selection method. We analyse the complexity of the proposed algorithm in Appendix \ref{sec:computational_complexity}. We now give principled new derivations of the optimal strategy leading to acquisition functions for a variety of widely-used loss functions.

\textbf{Derivation for the regression}
Substituting the squared error loss $\ell_t(\theta)=L(\theta; x_t,y_t)= (f_\theta(x_t)-y_t)^2$ into Equation \ref{eq:beta_propto} yields to:
\begin{equation}
    \label{eq:beta_reg}
    \beta_t \propto n_B/T\cdot\sqrt{\underbrace{b(x_t)^4}_{(i)} + 6\underbrace{b(x_t)^2 \sigma(x_t)^2}_{(ii)} -4\underbrace{b(x_t)m_3(x_t)}_{(iii)}+\underbrace{m_4(x_t)}_{(iv)} },
\end{equation}
where $b(x_t)=f_\theta(x_t)-\mathbb{E}_{\pi(y|x_t)}[y]$ is the bias (prediction discrepancy), (3) $\sigma(x_t)^2=V_{\pi(y|x_t)}[y]$ the predictive variance, and $m_3, m_4$\footnote{The third central moment is given by $m_3(x_t) =  \mathbb{E}_{\pi(y|x_t)}[(y-\mu(x_t))^3]=\kappa_3 \sigma(x_t)^3$ with $\kappa_3$ the skewness of the surrogate's predictions and the fourth central moment $m_4(x_t) =  \mathbb{E}_{\pi(y|x_t)}[(y-\mu(x_t))^4]=\kappa_4 \sigma(x_t)^4$ with $\kappa_4$ the kurtosis of the surrogate's predictions.} the third and fourth central moments under $\pi$.

As in \citet{kossen2021active}, both the bias and variance of the surrogate predictions appear, but here they also interact, and additional higher-order terms arise through the skewness (third moment) and kurtosis (fourth moment). (i) The first term grows rapidly with the bias, making the selection highly sensitive to systematic errors. (ii) The second term couples bias and variance, meaning that uncertainty has a stronger impact in regions where the model is already inaccurate. In contrast to \citet{kossen2021active}, variance is no longer independent. If the bias is zero (i.e., $f_\theta$ and $\pi$ agree), this term vanishes. (iii) The third moment captures skewness: when bias and skewness have the same sign, the selection probability decreases, and when they differ, it increases (see Appendix \ref{appendix:derivations}, Figure \ref{fig:illustration_regression} for an illustrative example). (iv) The fourth moment reflects kurtosis (tail heaviness), promoting the selection of points with heavy-tailed or highly variable predictions, independently of $f_\theta$.

Overall, the strategy prioritises regions with large bias, high uncertainty, or heavy-tailed behaviour. These quantities can be estimated using probabilistic models (e.g., Gaussian Processes \citep{williams2006gaussian} or Bayesian neural networks) or approximated via methods such as deep ensembles \citep{lakshminarayanan2017simple}.
\begin{remark}
If $\pi$ is symmetric (e.g., Gaussian), then $m_3=0$, and for Gaussian $\pi$, $m_4=3\sigma^4$, simplifying the expression.
\end{remark}

The mean absolute error strategy simplifies to $\beta_t \propto n_B/T\cdot\sqrt{b(x_t)^2 + \sigma(x_t)^2}$, which is the same objective as \citep{kossen2021active} up to the square root scaling that amplifies small values, and mitigating overconfidence.

The \textbf{derivation for the classification} is presented and analysed in Appendix \ref{appendix:derivations} for the log-loss and 0--1 loss. Other loss functions (e.g., Brier score) can be handled similarly, though Equation~\ref{eq:beta_propto} remains the most general formulation.

\textbf{Practical considerations: surrogate design and cold-start problem} \citet{kossen2021active} show that both diversity, obtained by using a surrogate different from the evaluated model, and fidelity are key to sample efficiency. Building on these insights, we design lightweight surrogates suited to online deployment: diversity is achieved through a different model family (e.g., Random Forest \citep{breiman2001random} or Gaussian Process), while fidelity for deep models is obtained by leveraging the evaluated model's latent representations. This requires only a single forward pass through the evaluated model and avoids additional large models or costly updates, which is essential for high-throughput streams. 

Importantly, the surrogate is already trained at the start of the stream using the available labelled training data and, when available, the validation set. The main cold-start issue in OAT therefore concerns the normalisation constant, which depends on future stream observations and must be estimated online. OAT consequently behaves similarly to uniform sampling at the beginning of the stream, progressively approaching the variance-optimal policy as more observations become available. A small validation set can further initialise the normalisation estimate. 

Both the surrogate design and normalisation strategy are evaluated in the ablations of Appendices \ref{appendix:fashion} and \ref{appendix:cellcount}. Alternative strategies, such as mini-batch processing or maintaining a reservoir of past samples, could further improve its accuracy, although they fall outside the scope of this work. Here, we deliberately focus on the most constrained setting, where discarded data cannot be reconsidered.

\section{Experiments}
\label{sec:exp}

We evaluate OAT along three axes: first, statistical efficiency and variance reduction in controlled settings; second, scalability to deep models; and third, practical label savings in a real-world scientific application. Throughout, we compare OAT using the second moment strategy (Equation \ref{eq:beta_propto}) with uniform sampling, the first-moment OAT strategy (defined as $ \beta_t \propto n_B/T\cdot\mathbb{E}_{y_t|x_t\sim \pi}[\ell_t(\theta)]$ \citep{kossen2021active}), and with a label-aware oracle. Apart from the controlled experiments, we report the median squared error of the risk estimate as a function of the number of observed points across independent evaluation streams. We use the median to characterise the typical performance of the estimator while limiting the influence of occasional evaluation streams with unusually large errors. We additionally report the relative labelling cost, defined as the fraction of labels required by OAT to reach the performance of uniform sampling \citep{kossen2021active}. Appendix \ref{appendix:exp_details} provides complete experimental details, additional results, compute resources, and runtimes. Code is available at \href{https://github.com/HugoSchmutz/OAT}{github.com/HugoSchmutz/OAT}.

\subsection{Controlled experiments: variance reduction and unbiasedness}

\begin{figure}[!h]
    \centering
    \includegraphics[width=0.99\textwidth]{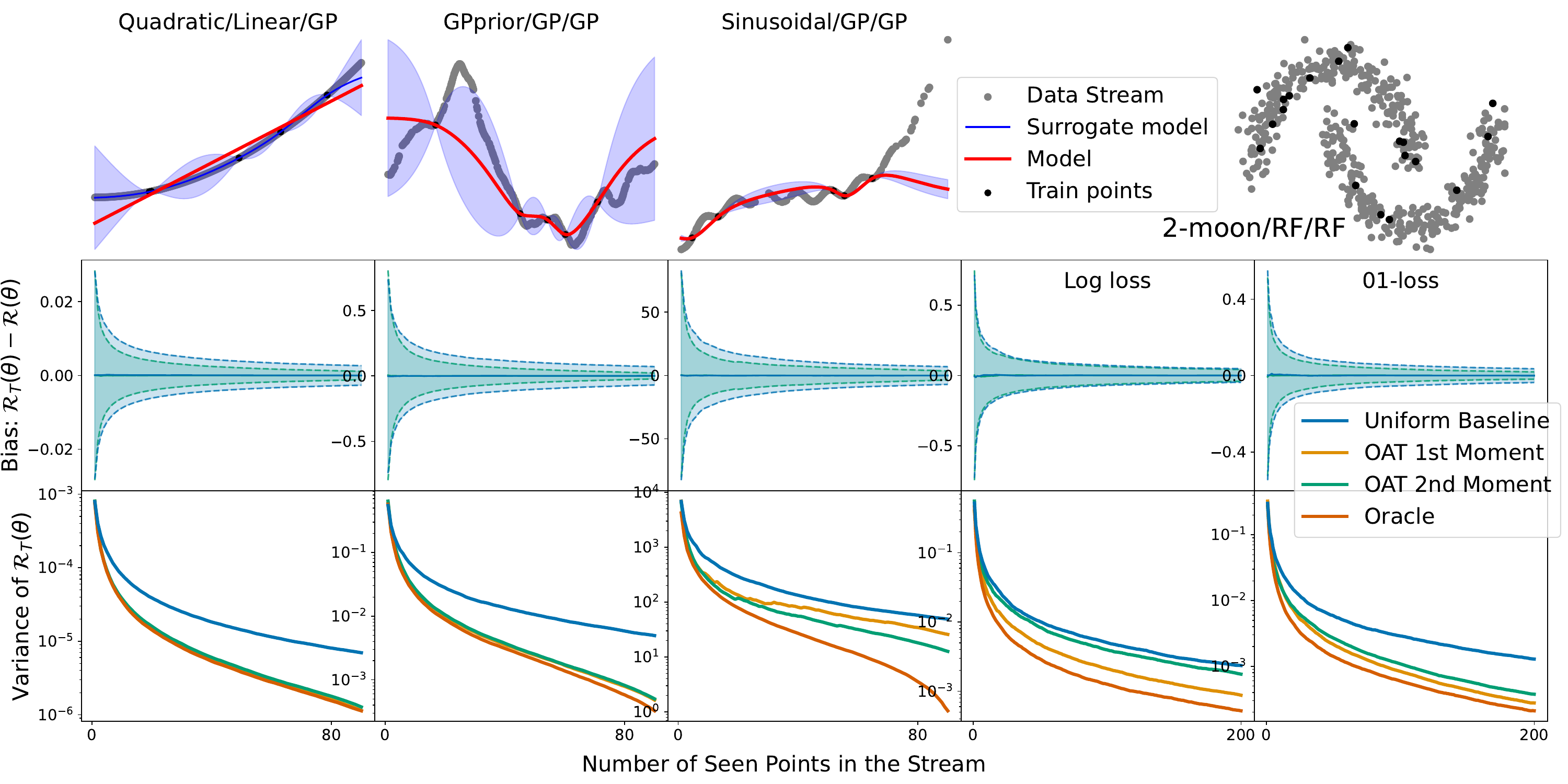}
    \caption{Online Active Testing improves risk estimation across diverse synthetic settings. Each column corresponds to a different combination of data structure, prediction model, and surrogate. Top row: regression and classification scenarios at the onset of the data stream (grey dots), showing the training data (black), the model under evaluation (red), and the surrogate model (blue). Middle and bottom rows: bias and variance of the risk estimator, respectively, as a function of the number of observations seen in the stream, for different loss functions (MSE for regression; log-loss and 0--1 loss for classification) and sampling strategies.}
    \label{fig:synthetic}
\end{figure}

We first empirically validate the statistical properties established theoretically and illustrate the sample-efficiency gains of OAT in controlled settings (as in previous work \citep{kossen2021active}). In particular, we assess whether the proposed estimators remain unbiased while reducing the variance of risk estimates compared with uniform sampling. As illustrative examples, we actively evaluate a Gaussian Process and a linear regression model, as well as a random forest for classification. In the regression setting, we estimate the squared error, while for classification, we estimate the log-loss and 0-1 loss. The Gaussian Process and random forest surrogates are retrained adaptively on all selected samples. Figure \ref{fig:synthetic} shows the performance of OAT with the first- and second-moment sampling strategy compared to the uniform baseline and the oracle. Across all settings, OAT remains unbiased, while substantially producing tighter confidence bands compared to uniform sampling in all settings (reflecting reduced variance) and approaches the oracle performance. Going further, we compared OAT with another risk estimator by proposing an online adaptation of Active Risk Estimation (ARE) of \citet{sawade2010active} (see Appendix \ref{sec:ARE}).

\subsection{Scaling to deep models for images}
We next ask whether the gains observed in controlled settings persist when the evaluated model is a deep neural network and the input space is high-dimensional, considering both classification and regression tasks on image data. For both tasks, we report the median squared error of the risk estimates for the different strategies (smoothed using a Gaussian kernel) and the relative labelling cost of OAT compared to the uniform baseline, highlighting the improved sample efficiency of the proposed approach.

\begin{wrapfigure}{r}{0.6\textwidth}
\vspace{-10pt}
\begin{minipage}{0.6\textwidth}
    \centering
    \includegraphics[width=0.99\linewidth]{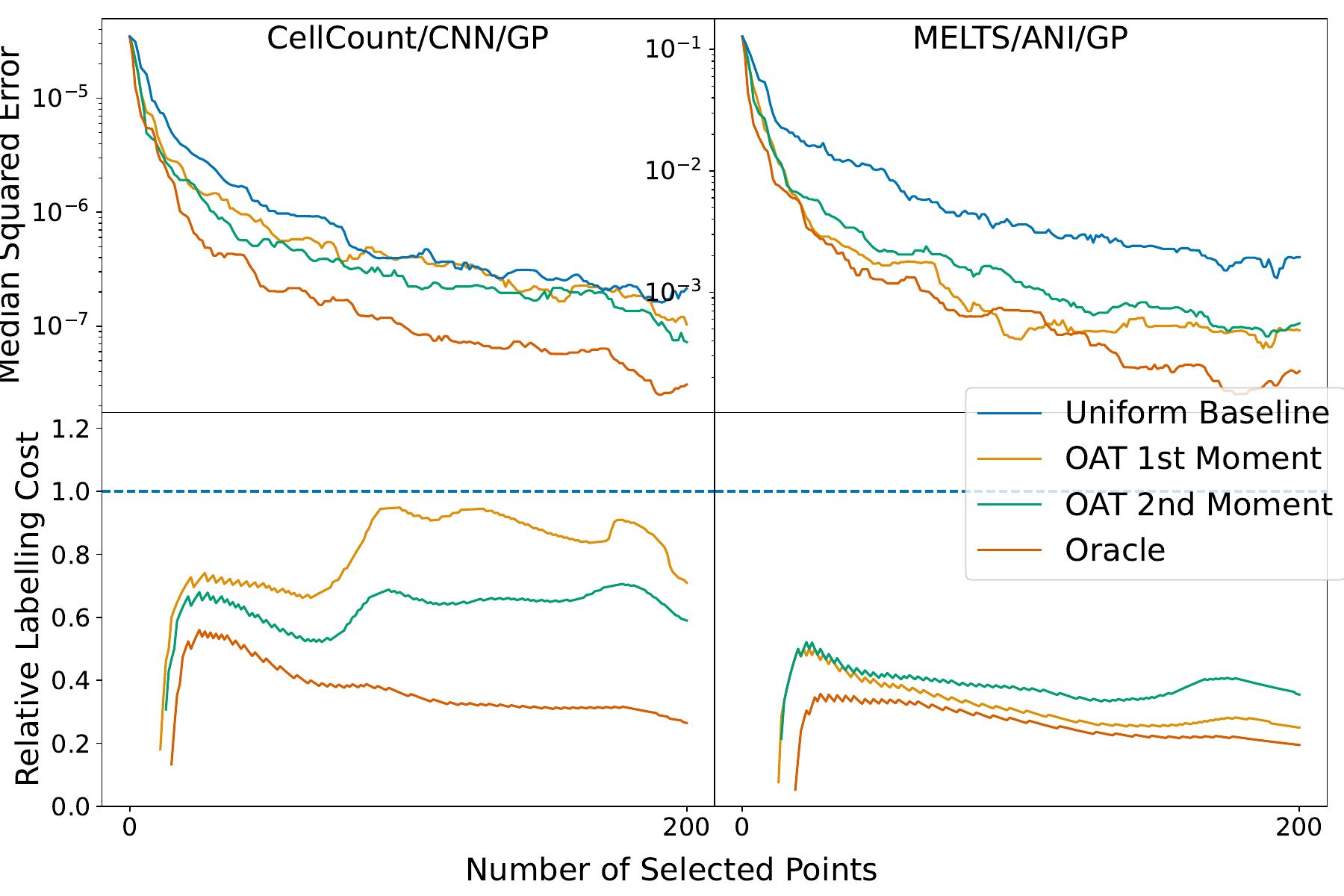}
    \caption{Online active testing for regression. Top: Median squared error of the risk estimate (log-scale) versus number of labelled samples. Bottom: relative labelling cost versus uniform baseline (dashed). Left: CellCount (CNN and GP surrogate). Right: MELTS energy prediction (ANI and GP).}
    \label{fig:CellCountMELTS}
\end{minipage}
\vspace{-15pt}
\end{wrapfigure}
\textbf{Regression: CellCount prediction} This task consists of predicting the number of cells (between $1$ and $200$) from synthetic greyscale fluorescence microscopy \citep{ding2021ccgan, ding2022continuous} ($64\times64$, see Appendix \ref{appendix:cellcount}). We trained a simple convolutional neural network (CNN) and evaluated the trained model on data streams with a labelling budget of $200$ samples. The surrogate model used is a Gaussian Process trained using the hidden representation of the CNN. Figure \ref{fig:CellCountMELTS} reports the median squared error of the risk estimates across $100$ independent test streams, along with the corresponding relative labelling cost.

\textbf{Classification: FashionMNIST} We consider the classification task of FashionMNIST \citep{xiao2017fashion} with a restricted training set of $250$ samples. A ResNet-18 \citep{he2016deep} is trained on this limited dataset, and we then assess its performance using OAT on a test data stream. Evaluation is performed under the log-loss with a labelling budget of $1,000$ samples, and the surrogate model is a Random Forest pre-trained on the training set and incrementally refined using the adaptively collected evaluation points. More details and results are given in Appendix \ref{appendix:fashion}. 

\textbf{When does the second moment matter?} 

\begin{wrapfigure}{rl}{0.45\textwidth}
\vspace{-25pt}
\begin{minipage}{0.45\textwidth}
    \centering
    \includegraphics[width=0.99\linewidth]{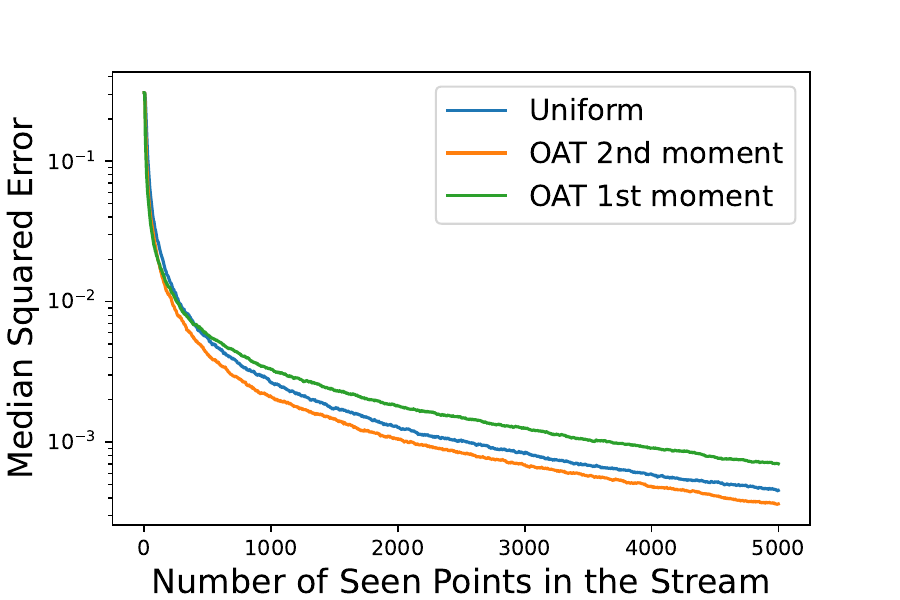}

    \caption{While the first-moment strategy may underperform the uniform baseline due to surrogate overconfidence, the second-moment strategy achieves better performance on FashionMNIST.}
    \label{fig:1st2nd}
\end{minipage}
\vspace{-15pt}
\end{wrapfigure}
The second-moment strategy is theoretically preferable to the first-moment strategy, as established in Section \ref{sec:opt_strat}. In practice, however, the two moments are highly correlated, and their estimation relies on a surrogate model whose errors can reduce the expected benefit of second-moment sampling. We therefore investigate whether the second moment can provide a practical advantage in challenging surrogate regimes. In particular, we consider an overconfident surrogate and find that the first-moment strategy can, in some cases, perform worse than uniform sampling, whereas the second-moment strategy still provides a substantial improvement. This experiment, detailed in Appendix \ref{appendix:fashion}, illustrates the practical robustness of the second-moment criterion when surrogate estimates of the loss are unreliable.

\subsection{Real-world application to quantum chemistry data for molecular simulation (MELTS)}

Finally, we evaluate OAT in a real scientific setting where acquiring a label requires an expensive quantum-chemistry computation. Molecular dynamics (MD) provides a particularly relevant example: molecular configurations are generated sequentially along trajectories, while obtaining accurate reference energies and forces requires electronic-structure calculations that can become a major computational bottleneck. Although configurations can be stored, performing these calculations for every configuration may be prohibitively costly. This motivates methods that allocate a limited budget of expensive evaluations online, using information gathered from previous observations without requiring access to future configurations. Beyond estimating model performance, such evaluations can also inform decisions such as whether to correct a machine-learning-generated trajectory.

Machine-learning interatomic potentials aim to alleviate this computational burden by approximating the molecular potential-energy surface from atomic configurations. However, generating the reference energies and forces needed to train and evaluate these models remains expensive. This has motivated active learning approaches such as MELTS \citep{bispo2025melts}, which select configurations to label for model training. OAT addresses the complementary problem of efficiently evaluating an already-trained model on a stream of configurations. In this context, configurations arise dynamically along simulation trajectories and may not be available in advance, naturally connecting to membership-query synthesis settings \citep{cacciarelli2024active}. We consider the MELTS Fulvene dataset \citep{bispo2025melts}, consisting of molecular geometries along with their associated reference energies. The dataset is publicly available\footnote{\url{https://zenodo.org/records/16900694}}. We train an ANI model \citep{smith2017ani} on $20\%$ of the dataset and evaluate the trained model on data streams using a labelling budget of $200$. The surrogate model is a Gaussian Process trained on representations extracted from the ANI model. Results over $100$ repetitions are shown in Figure \ref{fig:CellCountMELTS}. OAT matches the accuracy of uniform sampling using only approximately $35\%$ of its labels (compared with $20\%$ for the label-aware oracle). In a setting where each acquired label requires an expensive quantum-chemistry computation, this represents a substantial reduction in evaluation cost.

\section{Limitations and Conclusion}
\label{sec:conclusion}
Adaptive strategies substantially reduce the estimation error compared to uniform sampling, confirming the advantage of prioritising informative samples under a fixed labelling budget. Interestingly, while the first-moment (\citep{kossen2021active}) and second-moment (ours, Equation \ref{eq:beta_propto}) strategies perform similarly in some regimes, the second-moment approach tends to be more robust across experiments, especially when the surrogate is overconfident, suggesting that incorporating uncertainty helps mitigate surrogate approximation errors. Finally, in some settings, the gap between OAT and the oracle highlights the impact of an imperfect surrogate. However, OAT strategies consistently capture a significant fraction of the oracle benefit, demonstrating their effectiveness. 

We introduced OAT, a framework for unbiased and sample-efficient evaluation of machine learning models in streaming settings, where sampling decisions are irrevocable, and future or discarded samples cannot be revisited. Our findings highlight a key principle: effective sampling should jointly account for uncertainty to explore poorly understood regions of the input space, and loss magnitude to focus on regions where the model is likely to wrongly predict. This perspective opens the door to designing robust, adaptive evaluation strategies that remain effective under real-world constraints. We discuss the societal impact of this work in Appendix \ref{appendix:societal_impact}.

Despite its theoretical guarantees, our approach has several limitations. First, the sampling strategy is derived for a single loss function, which prevents simultaneous optimisation for multiple evaluation metrics (for example, accuracy and calibration). Second, the effectiveness of the method depends on the quality of the surrogate model used to approximate $\mathbb{E}_{y|x}[\ell^2]$. In low-data regimes, poorly calibrated models can trigger the cold-start issue and lead to suboptimal sampling decisions. Empirically, the benefit of second-moment sampling over first-moment is not consistent. This suggests that, in practice, the benefits of variance-aware sampling can be limited by approximation errors and model misspecification or calibration.

Several directions could extend this work. A natural extension is to consider non-stationary or drifting data streams \citep{shan2019online, liu2021online}. Another promising direction is to directly learn the risk (like \citealt{kossen2022active} in the pool-based setting) or its moments in a deep learning setting using dedicated models (e.g., evidential or energy-based approaches), bypassing the need for explicit surrogate distributions. Addressing the normalising constant cold-start problem is also critical; hybrid strategies that interpolate between uniform sampling and adaptive importance sampling, similar to the method of \citet{puheng_robust2025}, could provide more stable performance in early stages. Finally, OAT could also be extended to manage both multi-loss and multi-model evaluation or model ranking.

\begin{ack}
This work received support from the French government under the France 2030 investment plan, as part of the Initiative d'Excellence d'Aix-Marseille Université - A*MIDEX (AMX-22-IN1-48).

We additionally thank Mario Barbatti (Aix-Marseille University, CNRS, ICR) and Matheus de Oliveira Bispo (Aix-Marseille University, CNRS, ICR) for their time and insightful discussions on the challenges of machine-learning potentials and molecular simulations, which inspired us to consider the problem of online active testing. 

We gratefully acknowledge the Laboratoire d'Informatique et des Systèmes (Aix-Marseille Université, CNRS UMR 7020) cluster operations team for maintaining the computing resources used in this study.
\end{ack}

\bibliographystyle{plainnat}
\bibliography{neurips}


\appendix
\section{Proof of Theorem \ref{th:unbiased}, unbiasedness of the estimator}
\label{appendix:proof_unbiased}
\paragraph{Theorem \ref{th:unbiased}}\emph{
\textbf{Unbiasedness} Let $T\geq1$. If $\beta_t>0$ for all $t\in [\![1,T]\!]$, then $\mathcal{R}_T(\theta)$ is unbiased: $$\mathbb{E}_{\mathcal{F}_{T}}[\mathcal{R}_T(\theta)]=\mathcal{R}(\theta).$$}

\vspace{5pt}
\begin{proof}
    The proof is similar to \citep{ganti2012upal}. We have to consider the expectation with respect to all the random variables involved, i.e. all couples $(x_t,y_t,r_t)$ for $t \in [\![1,T]\!]$.
    First, we remark that $\forall t \in [\![1,T]\!]$, we have that $L(\theta;x_t,y_t) = \ell_t(\theta)$ is $\mathcal{F}_{t}$-measurable,
    $$\mathbb{E}[\ell_t(\theta)|\mathcal{F}_{t}]=\ell_t(\theta).$$
    Additionally, $\beta_t$ is $\mathcal{F}_{t-1}\cup\sigma(x_t)$-measurable, thus, $\forall t  \in [\![1,T]\!]$, we can compute the expectation:
    
    \begin{equation*}
    \begin{split}
        \mathbb{E}_{\mathcal{F}_T}\left[\frac{r_t}{\beta(x_t)} \ell_t
(\theta)\right] &= \mathbb{E}_{\mathcal{F}_{t-1, x_t,y_t,r_t}}\left[\frac{r_t}{\beta(x_t)} \ell_t
(\theta)\right] \\
&= \mathbb{E}_{x_t,y_t,\mathcal{F}_{t-1}}\left[\mathbb{E}_{r_t}\left[\frac{r_t}{\beta(x_t)} \ell_t
(\theta)|\mathcal{F}_{t-1}, x_t, y_t\right]\right]\\
&= \mathbb{E}_{x_t,y_t,\mathcal{F}_{t-1}}\left[\frac{1}{\beta_t}\mathbb{E}_{r_t}\left[r_t |\mathcal{F}_{t-1}, x_t, y_t\right]\ell_t
(\theta)\right]\\
&= \mathbb{E}_{x_t,y_t,\mathcal{F}_{t-1}}\left[\frac{1}{\beta_t}\mathbb{E}_{r_t}\left[r_t |\mathcal{F}_{t-1}, x_t, y_t\right]\ell_t
(\theta)\right]\\
&= \mathbb{E}_{x_t,y_t,\mathcal{F}_{t-1}}\left[\ell_t
(\theta)\right]= \mathbb{E}_{\mathcal{F}_{t-1}}\left[\mathcal{R}(\theta)\right]=\mathcal{R}(\theta).
    \end{split}
\end{equation*}
    
Finally, by linearity of the expectation, we have to compute the expectation of the estimator:
    \begin{equation*}
    \begin{split}
        \mathbb{E}_{\mathcal{F}_T}[\mathcal{R}_T(\theta)] &= \frac{1}{T}\sum_{t=1}^T \mathbb{E}_{\mathcal{F}_T}\left[\ell_t(\theta)\right] \\
        & = \frac{1}{T}\sum_{t=1}^T \mathbb{E}_{x_t,y_t,r_t,\mathcal{F}_{t-1}}\left[\frac{r_t}{\beta(x_t)} \ell_t
(\theta)\right] \\
& = \frac{1}{T}\sum_{t=1}^T \mathcal{R}(\theta)= \mathcal{R}(\theta).\\
    \end{split}
\end{equation*}

\end{proof}

\newpage
\section{Proof of Theorem \ref{th:deviation}, deviation and consistency}

\label{appendix:proof_deviation}
\paragraph{Theorem \ref{th:deviation}}\emph{\textbf{Deviation and consistency:}
Assume that the loss function is non-negative and bounded, i.e., for all $(x,y) \sim p$, $0 \leq L(\theta; x,y) \leq M$ for some constant $M > 0$. Suppose further that there exists $\beta_{\min} > 0$ such that $\beta_t \geq \beta_{\min}$ for all $t \in [\![1,T]\!]$. Then, for any $\delta \in (0,1)$,
    \begin{equation*}
        P\left(|\mathcal{R}_T(\theta)-\mathcal{R}(\theta)|>\frac{M}{\beta_{min}}\sqrt{\frac{2\ln{(2/\delta)}}{T}}\right)<\delta.
    \end{equation*}}
\vspace{5pt}

\begin{proof}
    Let's consider the sequence of random variable $M1,\cdots,M_T$ defined for all $t \in  [\![1,T]\!]$ as:
    $$M_t=\frac{r_t}{\beta_t}\ell_t(\theta)-\mathcal{R}(\theta).$$
    Since $\beta_t\geq \beta_{min}$ and $L$ is bounded and, then $\mathcal{R}(\theta)$ is too, we have that $|M_t|\leq M/\beta_{min}$. In what follow we prove that the sequence $Z_t=\sum_{i=1}^{t}M_t$ (with $Z_0=0$) is a martingale. For all $t$, we have:
    
    $$\mathbb{E}_{\mathcal{F}_t}[|Z_t|]\leq tM/\beta_{min}<+\infty,$$
    and
    \begin{equation*}
    \begin{split}
        \mathbb{E}_{\mathcal{F}_t}[Z_t | Z_0, \cdots, Z_{t-1}]&= \mathbb{E}_{x_t,y_t,r_t}[M_t + Z_{t-1} | Z_0, \cdots, Z_{t-1}] \\
        & = Z_{t-1} + \mathbb{E}_{x_t,y_t,r_t}[M_t  | Z_0, \cdots, Z_{t-1}]\\
        & = Z_{t-1} + \mathbb{E}_{x_t,y_t,r_t}\left[\frac{r_t}{\beta_t}\ell_t(\theta) | Z_0, \cdots, Z_{t-1}\right]-\mathcal{R}(\theta)\\
        & = Z_{t-1} + \mathcal{R}(\theta)-\mathcal{R}(\theta)\\
        & = Z_{t-1}.\\
    \end{split}
\end{equation*}
Therefore, the sequence $(Z_t)_{t\geq0}$ is a martingale. Additionally, we have $|Z_{t+1}-Z_t|=|M_{t+1}|\leq M/\beta_{min}.$

Using $Z_T=T(\mathcal{R}_T(\theta)-\mathcal{R}(\theta))$ and applying Azuma's inequality \citep{azuma1967weighted}:
$$P\left(|\mathcal{R}_T(\theta)-\mathcal{R}(\theta)|>\frac{\lambda M}{\beta_{min}\sqrt{T}}\right)=P\left(|Z_T|>\frac{\lambda M\sqrt{T}}{\beta_{min}}\right)\le2e^{-\lambda^2/2}.$$
Setting $\lambda=\sqrt{2\ln{(2/\delta)}}$ leads to the theorem's formulation.
\end{proof}

\newpage
\section{Proof of Theorem \ref{th:variance}, computation of the variance}

\label{appendix:proof_variance}
\paragraph{Theorem \ref{th:variance}}\emph{\textbf{Variance expression:} Let $T > 0$, and assume $\beta_t > 0$ for all $t \in [\![1,T]\!]$. The variance of $\mathcal{R}_T(\theta)$ is given by
    \begin{equation*}
        V_{\mathcal{F}_T}[\mathcal{R}_T(\theta)] =\frac{V_{x,y}[L(\theta;x,y)]}{T}+\frac{1}{T^2}\sum_{t=1}^T\mathbb{E}_{x_t,y_t, \mathcal{F}_{t-1}}\left[\frac{1-\beta_t}{\beta_t} L(\theta;x_t,y_t)^2\right].
    \end{equation*}}
\vspace{5pt}

\begin{proof}
    We denote $\mathcal{S}_{T}$ the stream of samples (always observed) and labels (observed or unobserved) of the stream at time $T$, $\mathcal{S}_{T}=\{(x_t,y_t)\}_{t\leq T}$.

By the definition of the variance and unbiasedness of the estimator, we have:
\begin{equation*}
    \begin{split}
        V_{\mathcal{F}_T}[\mathcal{R}_T(\theta)] &= \mathbb{E}_{\mathcal{F}_T}[\mathcal{R}_T(\theta)^2]-\mathbb{E}_{\mathcal{F}_T}[\mathcal{R}_T(\theta)]^2 \\
        & = \mathbb{E}_{\mathcal{F}_T}[\mathcal{R}_T(\theta)^2]-\mathcal{R}(\theta)^2, \\
\end{split}
\end{equation*}
which, by the tower property of expectations, by denoting ${\bm r}=\{r_1,\cdots,r_T\}$ and the definition of the variance, yields:
\begin{equation*}
    \begin{split}
        V_{\mathcal{F}_T}[\mathcal{R}_T(\theta)] & = \mathbb{E}_{\mathcal{S}_{T}}[\mathbb{E}_{\bm r}[\mathcal{R}_T(\theta)^2|\mathcal{S}_{T}]]-\mathcal{R}(\theta)^2 \\
        & = \mathbb{E}_{\mathcal{S}_{T}}\Big[V_{\bm r}[\mathcal{R}_T(\theta)|\mathcal{S}_{T}] + \mathbb{E}_{\bm r}[\mathcal{R}_T(\theta)|\mathcal{S}_{T}]^2\Big]-\mathcal{R}(\theta)^2 \\
        & = \mathbb{E}_{\mathcal{S}_{T}}[V_{\bm r}[\mathcal{R}_T(\theta)|\mathcal{S}_{T}]] + \mathbb{E}_{\mathcal{S}_{T}}[\mathbb{E}_{\bm r}[\mathcal{R}_T(\theta)|\mathcal{S}_{T}]^2]-\mathcal{R}(\theta)^2.
    \end{split}
\end{equation*}

The expectation of $\mathcal{R}_T(\theta)$ knowing $\mathcal{S}_{T}$ is equal to the Monte Carlo estimator of the risk, observing all labels:
$$\mathbb{E}_{\bm r}[\mathcal{R}_T(\theta)|\mathcal{S}_{T}] = \frac{1}{T}\sum_{t=1}^T \ell_t(\theta):=\mathcal{R}_T^{MC}(\theta).$$

The stream being independent and identically distributed, the Monte Carlo estimator is also an unbiased estimator of $\mathcal{R}(\theta)$ and has a variance $V_{\mathcal{S}_{T}}[\mathcal{R}_T^{MC}(\theta)]=V_{x,y}[L(\theta;x,y)]/T$. Thus, by definition of the variance:
\begin{equation*}
    \begin{split}
        V[\mathcal{R}_T(\theta)] & =\mathbb{E}_{\mathcal{S}_{T}}[V_{\bm r}[\mathcal{R}_T(\theta)|\mathcal{S}_{T}]] + \mathbb{E}_{\mathcal{S}_{T}}[\mathcal{R}_T^{MC}(\theta)^2]-\mathcal{R}(\theta)^2 \\
        & =\mathbb{E}_{\mathcal{S}_{T}}[V_{\bm r}[\mathcal{R}_T(\theta)|\mathcal{S}_{T}]] + \mathbb{E}_{\mathcal{S}_{T}}[\mathcal{R}_T^{MC}(\theta)^2]-\mathbb{E}_{\mathcal{S}_{T}}[\mathcal{R}_T^{MC}(\theta)]^2\\
        & =\mathbb{E}_{\mathcal{S}_{T}}[V_{\bm r}[\mathcal{R}_T(\theta)|\mathcal{S}_{T}]] + V_{\mathcal{S}_{T}}[\mathcal{R}_T^{MC}(\theta)]\\
        & =\mathbb{E}_{\mathcal{S}_{T}}[V_{\bm r}[\mathcal{R}_T(\theta)|\mathcal{S}_{T}]] + \frac{V_{x,y}[L(\theta;x,y)]}{T}.
    \end{split}
\end{equation*}

From this point, we need to consider the first term $\mathbb{E}_{\mathcal{S}_{T}}[V_{\bm r}[\mathcal{R}_T(\theta)|\mathcal{S}_{T}]]$ and we will start by attacking the variance $V_{\bm r}[\mathcal{R}_T(\theta)|\mathcal{S}_{T}]$. By definition:

\begin{equation*}
    \begin{split}
        V_{\bm r}[\mathcal{R}_T(\theta)|\mathcal{S}_{T}]&=\mathbb{E}_{\bm r}[(\mathcal{R}_T(\theta)-\mathbb{E}_{\bm r}[\mathcal{R}_T(\theta)|\mathcal{S}_{T}])^2|\mathcal{S}_{T}]\\
        &=\mathbb{E}_{\bm r}[(\mathcal{R}_T(\theta)-\mathcal{R}_T^{MC}(\theta))^2|\mathcal{S}_{T}]\\
        &=\mathbb{E}_{\bm r}\left[\left(\frac{1}{T}\sum_{t=1}^T  \left(\frac{r_t}{\beta_t}-1\right)\ell_t(\theta)\right)^2\mid\mathcal{S}_{T}\right]\\
        &=\frac{1}{T^2}\sum_{t,{t'}=1}^T\mathbb{E}_{r_t,r_{t'}}\left[ \left(\frac{r_t}{\beta_t}-1\right) \left(\frac{r_{t'}}{\beta_{t'}}-1\right) \ell_t(\theta)
        \ell_{t'}(\theta)
        |\mathcal{S}_{T}\right].
    \end{split}
\end{equation*}
We attack this term by first considering the terms for which $t\neq {t'}$. We will assume, without loss of generality, that ${t'} < t$, noting that by symmetry the same set of arguments can be similarly applied
when $t < {t'}$.

Using the tower property on the first term and the fact that $t'< t$, thus $(r_{t'}/\beta(x_{t'})-1)\ell_{t'}(\theta)$ is deterministic given $\mathcal{F}_{t-1}$ and $\beta_t$ is deterministic given $\mathcal{F}_{t-1}$ and $\mathcal{S}_T$, we have:

\begin{equation*}
    \begin{split}
         \mathbb{E}_{r_t,r_{t'}}&\left[ \left(\frac{r_t}{\beta_t}-1\right) \left(\frac{r_{t'}}{\beta_{t'}}-1\right) \ell_t(\theta)
        \ell_{t'}(\theta)
        |\mathcal{S}_{T}\right]\\
        &= \mathbb{E}_{\mathcal{F}_{t-1}}\left[ \mathbb{E}_{r_t,r_{t'}}\left[ \left(\frac{r_t}{\beta_t}-1\right) \left(\frac{r_{t'}}{\beta_{t'}}-1\right) \ell_t(\theta)\ell_{t'}(\theta)|\mathcal{F}_{t-1},\mathcal{S}_{T}\right]|\mathcal{S}_{T}\right]\\
        &= \mathbb{E}_{\mathcal{F}_{t-1}}\left[ \left(\frac{r_{t'}}{\beta_{t'}}-1\right) \ell_{t'}(\theta)\ell_{t}(\theta)\mathbb{E}_{r_t}\left[ \frac{r_t}{\beta_t}-1|\mathcal{F}_{t-1},\mathcal{S}_{T}\right]|\mathcal{S}_{T}\right]\\
         &=0.\\
    \end{split}
\end{equation*}

Finally, we consider the terms with $t=t'$ noting $\beta_t$ is deterministic given $\mathcal{F}_{t-1}$ and $\mathcal{S}_T$:
\begin{equation*}
\begin{split}
    &\mathbb{E}_{r_t}\left[ \left(\frac{r_t}{\beta_t} -1\right)^2\ell_t(\theta)^2|\mathcal{S}_{T}\right]\\ 
    &\mathbb{E}_{r_t}\left[\left(\frac{r_t}{\beta_t} -1\right)^2|\mathcal{S}_{T}\right]\ell_t(\theta)^2\\ 
    & \quad= \mathbb{E}_{\mathcal{F}_{t-1}}\left[V_{r_t}\left[ \left(\frac{r_t}{\beta_t} -1\right)|\mathcal{F}_{t-1},\mathcal{S}_{T}\right]|\mathcal{S}_{T}\right]\ell_t(\theta)^2\\
    & \quad= \mathbb{E}_{\mathcal{F}_{t-1}}\left[\frac{1}{\beta_t^2}V_{r_t}\left[r_t|\mathcal{F}_{t-1},\mathcal{S}_{T}\right]|\mathcal{S}_{T}\right]\ell_t(\theta)^2\\
    & \quad= \mathbb{E}_{\mathcal{F}_{t-1}}\left[\frac{1-\beta_t}{\beta_t} \ell_t(\theta)^2|\mathcal{D}_{T}\right]\\
    & \quad=\frac{1-\beta_t}{\beta_t} \ell_t(\theta)^2.
\end{split} 
\end{equation*}
Finally, putting everything together, we get:
\begin{equation*}
    \begin{split}
         V_{\mathcal{F}_T}[\mathcal{R}_T(\theta)] =\frac{V_{x,y}[L(\theta;x,y)]}{T}+\frac{1}{T^2}\sum_{t=1}^T\mathbb{E}_{x_t,y_t, \mathcal{F}_{t-1}}\left[\frac{1-\beta_t}{\beta_t} L(\theta;x_t,y_t)^2\right].
    \end{split}
\end{equation*}

\end{proof}

\paragraph{Uniform baseline and oracle variance analysis} We consider the baseline uniform strategy $\beta_t = n_B / T$. In this case, the variance simplifies to
    $$V_{\mathcal{F}_T}[\mathcal{R}_T(\theta)] = \frac{V_{x,y}[L(\theta;x,y)]}{n_B} + \left(\frac{1}{n_B}-\frac{1}{T}\right)\mathcal{R}(\theta)^2.$$
    
    The first term corresponds to the effective sample variance based on $n_B$ labels, while the second term is an importance-weighting penalty. This penalty shows that inverse-probability weighting inflates variance when the expected loss is large. In the limit $n_B = T$, we recover the standard Monte Carlo variance.
    
    On the other hand, a well-known oracle with access to the true labels would sample proportionally to the loss $\beta_t = n_B/T\cdot \ell_t(\theta)/\mathbb{E}[\ell_t(\theta)]$. This strategy is known to be optimal in classical importance sampling \citep{cohen2009stream,chu2011unbiased,mcbook}. However, it is not implementable in practice since the label $y_t$ is unknown at the time of selection. This strategy yields to a variance $$V_{\mathcal{F}_T}[\mathcal{R}_T(\theta)]=\left(\frac{1}{n_B}-\frac{1}{T}\right)\mathcal{R}(\theta)^2.$$

    The possible improvement for an active sampling strategy lies between these two variances in a range of $V_{x,y}[L(\theta;x,y)]/n_B$.

\newpage

\section{Proof of Theorem \ref{th:strat_opt}, optimal sampling strategy}

\label{appendix:proof_optimal}
\paragraph{Theorem \ref{th:strat_opt}}\emph{\textbf{Optimal sampling strategy}
    Under the budget constraint $\sum_{t=1}^T \beta_t = n_B$, the optimal sampling probabilities satisfy
    \begin{equation*}
        \beta_t^*(x_t) \propto n_B/T\cdot\sqrt{\mathbb{E}_{y|x}[\ell_t(\theta)^2]}.
    \end{equation*}}
\vspace{5pt}

\begin{proof}
    We recall that we denote $\mathcal{D}_{T}=\{x_1, \cdots, x_T\}$ as the set of all samples in the stream up to time $T$. From the proof of Theorem \ref{th:variance}, we have that \begin{equation*}
    \begin{split}
        V_{\bm r}[\mathcal{R}_T(\theta)|\mathcal{D}_{T}] &= \frac{1}{T^2}\sum_{t=1}^T \frac{1-\beta_t}{\beta_t} \ell_t(\theta)^2= \frac{1}{T^2}\sum_{t=1}^T \frac{\ell_t(\theta)^2}{\beta_t} - \frac{1}{T^2}\sum_{t=1}^T \ell_t(\theta)^2.
    \end{split}
\end{equation*}
Therefore, we can express the anticipated variance of our estimator as
\begin{equation*}
    \mathbb{E}_{y|x}[V_{\bm r}[\mathcal{R}_T(\theta)|\mathcal{D}_{T}]] = \frac{1}{T^2}\sum_{t=1}^T \frac{\mathbb{E}_{y_t|x_t}[\ell_t(\theta)^2]}{\beta_t} - \frac{1}{T^2}\sum_{t=1}^T \mathbb{E}_{y_t|x_t}[\ell_t(\theta)^2]].
\end{equation*}
    Our objective is to minimise this anticipated variance under the budget constraint $\sum_{t=1}^T \beta_t = n_B$.  We consider the following optimisation problem:
    \begin{equation}
    \begin{aligned}
        \min_{\beta} \quad & \mathbb{E}_{y|x}[V_{\bm r}[\mathcal{R}_T(\theta)|\mathcal{D}_{T}]]\\
        \textrm{s.t.}  \quad & \sum_{t=1}^T \beta_t=n_B.
    \end{aligned}
\end{equation}
Since the second term is constant with respect to $\beta$, optimisation reduces to minimising the first term:
$$\argmin_\beta  \mathbb{E}_{y|x}[V_{\bm r}[\mathcal{R}_T(\theta)|\mathcal{D}_{T}]]= \argmin_\beta \sum_{t=1}^T \frac{\mathbb{E}_{y_t|x_t}[\ell_t(\theta)^2]}{\beta_t}.$$
Using the method of Lagrange multipliers, we introduce the auxiliary function
$$\Lambda(\beta,\lambda)= \sum_{t=1}^T \frac{\mathbb{E}_{y_t|x_t}[\ell_t(\theta)^2]}{\beta_t} +  \lambda\left(\sum_{t=1}^T \beta_t -n_B\right).$$

Then, critical points of the Lagrangian are found by solving the system of equations:

\begin{equation}
\Lambda(\beta,\lambda)=0 \quad \Leftrightarrow \quad \begin{cases}
      \sum_{t=1}^T \beta_t=n_B\\
      \frac{\mathbb{E}_{y_t|x_t}[\ell_t(\theta)^2]}{\beta_t^2}=\lambda
    \end{cases}\,.
\end{equation}

Then, we get, $\forall t$, $\beta_t=\sqrt{\frac{\mathbb{E}_{y_t|x_t}[\ell_t(\theta)^2]}{\lambda}}$. And by the first condition:
\begin{equation*}
    \sum_{t=1}^T \beta_t= n_B \quad \Leftrightarrow \quad \beta_t=n_B\,\,\frac{\sqrt{\mathbb{E}_{y_t|x_t}[\ell_t(\theta)^2]}}{\sum_{t'=1}^T \sqrt{\mathbb{E}_{y_{t'}|x_{t'}}[\ell_{t'}(\theta)^2]}}.
\end{equation*}
This concludes the proof. The optimal strategy is to select points proportionally to the square root of the second moment of loss in $y\mid x$.
\end{proof}

\textbf{Remark} (Efficiency over uniform baseline)
Unless the second moments $\mathbb{E}_{y|x}[\ell_t(\theta)^2]$ are constant across all inputs, the optimal strategy $\beta_t^*$ strictly improves over the uniform baseline. In particular, it achieves both a lower anticipated variance and a lower label complexity for a fixed estimation accuracy. The improvement arises because $\beta_t^*$ adapts to the heterogeneity of the data through the second moment of the loss. When all second moments are equal, no such adaptation is possible, and the uniform sampling strategy becomes optimal.

\begin{proof}
    Let compare the anticipated variance of $\mathcal{R}_T(\theta)$ at $\beta^*$ (denoted by $\mathcal{R}_T(\theta;\beta^*)$) with the estimator obtained with uniform distribution $\beta_{u,t}=n_B/T$ for any $t\leq T$ (denoted by $\mathcal{R}_T(\theta;\beta_u)$). Both these strategies lead to unbiased estimators; we can compare their anticipated variance.

    For the optimal strategy, we get:
    \begin{equation*}
    \mathbb{E}_{y|x}[V_{\bm r}[\mathcal{R}_T(\theta;\beta^*)|\mathcal{D}_{T}]] = \frac{1}{n_BT^2}\left(\sum_{t=1}^T \sqrt{\mathbb{E}_{y|x}[\ell_{t}(\theta)^2]}\right)^2 - \frac{1}{T^2}\sum_{t=1}^T \mathbb{E}_{y|x}[\ell_t(\theta)^2]].
\end{equation*}

On the other hand:
\begin{equation}
    \mathbb{E}_{y|x}[V_{\bm r}[\mathcal{R}_T(\theta;\beta_u)|\mathcal{D}_{T}]] =\frac{1}{n_BT}\sum_{t=1}^T \mathbb{E} _{y|x}[\ell_t(\theta)^2] - \frac{1}{T^2}\sum_{t=1}^T \mathbb{E}_{y|x}[\ell_t(\theta)^2]].
\end{equation}

Using the Cauchy-Schwarz inequality, we get that:
\begin{equation}
    \mathbb{E}_{y|x}[V[\mathcal{R}_T(\theta;\beta^*)|\mathcal{D}_{T}]] \leq \mathbb{E}_{y|x}[V[\mathcal{R}_T(\theta;\beta_u)|\mathcal{D}_{T}]] .
\end{equation}

The equality case of Cauchy-Schwarz yields $\beta_T=C\,\beta_u$, with $C\geq0$ (actually, with the budget constraint, we have $C=1$). We conclude that the optimal strategy $\beta^*$ has an anticipated variance strictly smaller than the uniform baseline as long as all second moments are not equal.
\end{proof}

\textbf{Remark} (Efficiency over first-moment strategy)
Unless the second moments $\mathbb{E}_{y|x}[\ell_t(\theta)^2]$ are proportional to the square of the first moments across all inputs, the optimal strategy $\beta_t^*$ strictly improves over the first moment strategy in terms of anticipated variance. 

\begin{proof}
Since the second term of this anticipated variance characterisation is constant with respect to the sampling policy, we will compare only the first term between the first- and second-moment strategies. The second-moment strategy leads to $\beta_t=n_B \frac{\sqrt{E_{y_t|x_t}[\ell_t(\theta)^2]}}{\sum_{t'=1}^T \sqrt{E_{y_{t'}|x_{t'}}[\ell_{t'}(\theta)^2]}}.$

The first term of the anticipated variance for the second moment strategy is $\frac{1}{n_BT^2}\left(\sum_{t=1}^T \sqrt{{E}_{y_t|x_t}[\ell_t(\theta)^2]}\right)^2.$

On the other hand, the first-moment strategy leads to $\beta_{t}=n_B\frac{E_{y_t|x_t}[\ell_t(\theta)]}{\sum_{t'=1}^T E_{y_{t'}|x_{t'}}[\ell_{t'}(\theta)]}$ and therefore the first term of the anticipated variance is $\frac{1}{n_BT^2}\left(\sum_{t=1}^T \frac{E_{y_t|x_t}[\ell_t(\theta)^2]}{E_{y_t|x_t}[\ell_t(\theta)]}\right)\left(\sum_{t=1}^T {E}_{y_t|x_t}[\ell_t(\theta)]\right).$

By applying Cauchy-Schwarz, we prove the second-moment strategy is never worse in terms of anticipated variance than the first-moment strategy, and the equality condition is given by $\sqrt{E_{y|x}[\ell_t(\theta)^2]} \propto E_{y|x}[\ell_t(\theta)]$. 
\end{proof}

\subsection{Cleaner version of the Theorem}
\label{sec:cleanth}
For simplicity, Theorem \ref{th:strat_opt} omits the condition that the $\beta_t$ are probabilities and thus, $\beta_t\in]0,1$=. In particular, the previous optimal sampling strategy can break this condition when the square root of the second moment of a sample $x_t$ is large relative to the others:
$$n_B\,\,\sqrt{\mathbb{E}_{y_t|x_t}[\ell_t(\theta)^2]} > \sum_{t'=1}^T \sqrt{\mathbb{E}_{y_{t'}|x_{t'}}[\ell_{t'}(\theta)^2]}.$$

We propose here a corrected version of the previous Theorem and an interpretation of the changes:

\begin{theorem}{Cleaner version of the optimal sampling Theorem}
    Under the budget constraint $\sum_{t=1}^T \beta_t = n_B$ and $\beta_t \in ]0,1]$ the optimal sampling probabilities satisfy
    $\beta_t^*(x_t) = \min\left(1, c \sqrt{\mathbb{E}_{y|x}[\ell_t(\theta)^2]}\right)$, with $c>0$ the unique constant satisfying $\sum_t \min\left(1, c \sqrt{\mathbb{E}_{y|x}[\ell_t(\theta)^2]}\right) = n_B$.
\end{theorem}

In particular, if we have for all $t$, $n_B\,\,\sqrt{\mathbb{E}_{y_t|x_t}[\ell_t(\theta)^2]} \leq\sum_{t'=1}^T \sqrt{\mathbb{E}_{y_{t'}|x_{t'}}[\ell_{t'}(\theta)^2]}$, then we fall back in the conclusion of Theorem \ref{th:strat_opt}:

$$\beta_t^*=n_B\,\,\frac{\sqrt{\mathbb{E}_{y_t|x_t}[\ell_t(\theta)^2]}}{\sum_{t'=1}^T \sqrt{\mathbb{E}_{y_{t'}|x_{t'}}[\ell_{t'}(\theta)^2]}}.$$
We propose below a sketch of this proof
\begin{proof}
    The lower bound constraint of $\beta_t$ is never active as the objective diverges in $0$( as long as $\mathbb{E}_{y_t|x_t}[\ell_t(\theta)^2] >0$, otherwise sample $x_t$ does not contribute and can be given $\beta_t=0$). Therefore, only the upper bound matters.
    
    The Lagrangian becomes:
    $$\Lambda(\beta,\lambda, \{\mu_t\}_{t=1}^T)= \sum_{t=1}^T \frac{\mathbb{E}_{y_t|x_t}[\ell_t(\theta)^2]}{\beta_t} +  \lambda\left(\sum_{t=1}^T \beta_t -n_B\right)+\sum_{t=1}^T\mu_t(\beta_t-1).$$

    We find that critical points should satisfy:
    \begin{equation}
    \Lambda(\beta,\lambda)=0 \quad \Leftrightarrow \quad \begin{cases}
          \sum_{t=1}^T \beta_t=n_B\\
          \frac{\mathbb{E}_{y_t|x_t}[\ell_t(\theta)^2]}{\beta_t^2}=\lambda+\mu_t\\
          \mu_t(\beta_t-1)=0
        \end{cases}\,.
    \end{equation}
    Analysing, $\beta_t<1$ and $\beta_t=1$ cases, we find that:
$$\beta_t^* = \min\left(1, c \sqrt{\mathbb{E}_{y|x}[\ell_t(\theta)^2]}\right),$$ 
where $c$ is the unique value such that  $\sum_t \min\left(1, c \sqrt{\mathbb{E}_{y|x}[\ell_t(\theta)^2]}\right) = n_B$.

\end{proof}

\textbf{Interpretation, risk and practical challenger} Samples $x_t$ with large second moment are systematically sampled. The remaining budget is then allocated to the other points according to the following formula:
$$\beta_t^* = \big(n_B - |S|\big)\frac{s_t}{\sum_{t' \in U} s_{t'}},$$
where $S=\left\{x_t|n_B\,\,\sqrt{\mathbb{E}_{y_t|x_t}[\ell_t(\theta)^2]} > \sum_{t'=1}^T \sqrt{\mathbb{E}_{y_{t'}|x_{t'}}[\ell_{t'}(\theta)^2]}\right\}$, the saturated set (points systematically sampled) and $U$ the unsaturated samples, the complement of $S$.

Computing $\beta_t^*$ according to Theorem \ref{th:strat_opt} may lead to underspending the label budget $n_B$ because we do not reallocate the budget of the saturated samples, and ultimately a higher variance. Note that the unbiasedness of the estimator is preserved. This risk is particularly important in large sampling streams ($n_B\sim T$) or heavy-tailed losses.

In practice, $c$ is not computable before observing all the second moments of the stream and therefore is not computable in the restrictive setting of this paper. A practical approach can be to compute $\beta_t=\min(1,c_t s_t)$ with $c_t$ that is updated according to the saturated points encountered. The study of the empirical impact of this cleaner version is left as future work.

\newpage
\section{Optimal strategy derivations and analysis}
\label{appendix:derivations}
In this section, we recall the analysis of the optimal strategy for regression presented in Section \ref{sec:opt_strat} with an illustrative figure to better understand the bias-3rd moment interaction. Additionally, we present the derivation of the optimal strategy for two classification losses, the log-loss and 0--1 loss.

\paragraph{Derivation for the regression}
Substituting the squared error loss $\ell_t(\theta)=L(\theta; x_t,y_t)= (f_\theta(x_t)-y_t)^2$ into Equation \ref{eq:beta_propto} yields to:
\begin{equation}
    \label{eq:beta_reg2}
    \beta_t \propto n_B/T\cdot\sqrt{\underbrace{b(x_t)^4}_{(i)} + 6\underbrace{b(x_t)^2 \sigma(x_t)^2}_{(ii)} -4\underbrace{b(x_t)m_3(x_t)}_{(iii)}+\underbrace{m_4(x_t)}_{(iv)} },
\end{equation}
where $b(x_t)=f_\theta(x_t)-\mathbb{E}_{\pi(y|x_t)}[y]$ is the bias, (3) $\sigma(x_t)^2=V_{\pi(y|x_t)}[y]$ the predictive variance, and $m_3, m_4$\footnote{ The third central moment is given by $m_3(x_t) =  \mathbb{E}_{\pi(y|x_t)}[(y-\mu(x_t))^3]=\kappa_3 \sigma(x_t)^3$ with $\kappa_3$ the skewness of the surrogate's predictions and the fourth central moment $m_4(x_t) =  \mathbb{E}_{\pi(y|x_t)}[(y-\mu(x_t))^4]=\kappa_4 \sigma(x_t)^4$ with $\kappa_4$ the kurtosis of the surrogate's predictions.} the third and fourth central moments under $\pi$.

\begin{figure}[!h]
    \centering
    \includegraphics[width=0.6\linewidth]{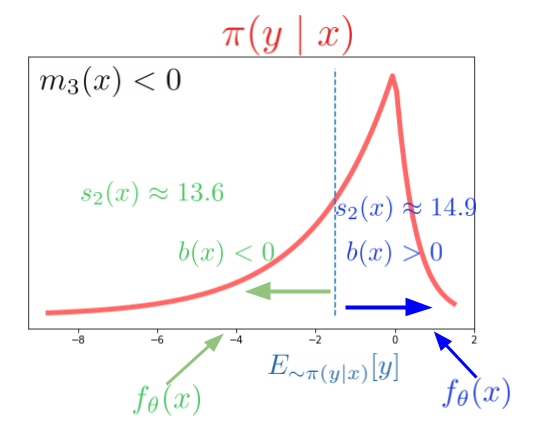}
    \caption{Illustrative example of the effect of the bias and skewness interaction on the selection probability with an asymmetric Laplace distribution. $s_2$ is the second moment of the loss.}
    \label{fig:illustration_regression}
\end{figure}

We analyse this expression through its statistical components and highlight key effects. As in \citet{kossen2021active}, both the bias and variance of the surrogate predictions appear, but here they also interact, and additional higher-order terms arise through the skewness (third moment) and kurtosis (fourth moment). (i) The first term grows rapidly with the bias, making the selection highly sensitive to systematic errors. (ii) The second term couples bias and variance, meaning that uncertainty has a stronger impact in regions where the model is already inaccurate. In contrast to \citet{kossen2021active}, variance is no longer independent. If the bias is zero (i.e., $f_\theta$ and $\pi$ agree), this term vanishes. (iii) The third moment captures skewness: when bias and skewness have the same sign, the selection probability decreases, and when they differ, it increases (see Figure \ref{fig:illustration_regression}). (iv) The fourth moment reflects kurtosis (tail heaviness), promoting the selection of points with heavy-tailed or highly variable predictions, independently of $f_\theta$.

Overall, the strategy prioritises regions with large bias, high uncertainty, or heavy-tailed behaviour. These quantities can be estimated using probabilistic models (e.g., Gaussian Processes or Bayesian neural networks) or approximated via methods such as deep ensembles \citep{lakshminarayanan2017simple}.
\begin{remark}
If $\pi$ is symmetric (e.g., Gaussian), then $m_3=0$, and for Gaussian $\pi$, $m_4=3\sigma^4$, simplifying the expression.
\end{remark}

For the mean absolute error, the strategy simplifies to $\beta_t \propto n_B/T\cdot\sqrt{b(x_t)^2 + \sigma(x_t)^2}$, which is the same objective as \citep{kossen2021active} up to the square root scaling that amplifies small values, so overconfidence in $\pi$.

\paragraph{Derivation for the classification}
For probabilistic classifiers $f_\theta(x_t)=\{p_\theta(y|x_t)\}_{y=1}^C$, $C$ the number of classes, evaluated with log-loss, we obtain from Equation \ref{eq:beta_propto} 

\begin{equation}
    \label{eq:beta_ce}
    \beta_t \propto n_B/T\cdot\sqrt{\underbrace{CE(\pi,p_\theta; x_t)^2}_{model\,\,  disagreement}+\underbrace{V_{\pi(y|x_t)}(\log(p_\theta(y|x_t)))}_{uncertainty}},
\end{equation}
where $CE(\pi,p_\theta; x_t)=-\sum_{y=1}^C \pi(y|x_t)\log(p_\theta(y|x_t))$. The first term captures disagreement between the model and the surrogate, while the second term emphasises uneven or sharp probability assignments. Compared to standard approaches \citep{kossen2021active}, this formulation places stronger emphasis on ``catastrophic'' mismatches, where the model assigns very low probability to likely labels.

Classification performance is often evaluated through the 0-1 loss, which leads to
\begin{equation}
    \label{eq:beta_01}
    \beta_t \propto n_B/T\cdot\sqrt{1-\pi(\argmax_y p_\theta(y|x_t)\mid x_t)}.
\end{equation}
This formulation is similar to \citet{kossen2021active}, up to the square root scaling, which prioritises points where the predicted class is uncertain under $\pi$.

\begin{remark}
Other scoring rules (e.g., Brier score \citep{gneiting2007strictly}) can be handled similarly, though Equation~\ref{eq:beta_propto} remains the most general formulation.
\end{remark}

\subsection{Computational complexity}
\label{sec:computational_complexity}
Computational efficiency is critical in online testing. In fact, the acquisition probability is lightweight: Equation \ref{eq:withsurrogate} only requires evaluating the surrogate on the current sample and updating the running estimate of the normalising constant. No optimisation is required at the acquisition step. In our implementation, this corresponds to one forward pass through the predictive model for latent feature extraction (already required for prediction), one evaluation of the lightweight surrogate, and negligible additional computation.

The main computational cost comes from surrogate updates after acquiring labels. With retraining after each acquisition, the total complexity is bounded by $\mathcal{O}(n_B |\mathcal{D}_{train} |+ n_B^2  + T)$, where $n_B$ is the labelling budget and $T$ the stream length. Thus, OAT is lighter compared with existing pool-based active testing frameworks \citealp[Appendix B.2]{kossen2021active}.

In its non-adaptive form, the computation cost comes only from the second-moment estimation, yielding a total complexity bounded by $\mathcal{O}(T)$, i.e. similar to the uniform baseline complexity.

\newpage
\section{Details on the experiments}
\label{appendix:exp_details}

We evaluate Online Active Testing (OAT) on synthetic and real-world datasets for both regression and classification. Performance is measured using the mean squared error or variance of the risk estimate, averaged over multiple independent runs.

In particular, our experiments have been conducted to validate our theoretical findings: unbiasedness, variance reduction, and approaching the label-aware oracle. The evaluation covers regression, classification, multiple loss functions, synthetic and image datasets, deep learning models, and a real-world molecular-simulation task. The experiments span the following scales:
\begin{table}[ht]
\centering
\caption{Dataset Configuration and Model Settings}
\label{tab:dataset-config}
\begin{tabular}{lllllll}
\toprule
Dataset & Dimension & Stream & Budget & Repetition & Model & Surrogate \\ 
\midrule
Synthetic regression & 1     & 90    & 25    & 20,000 & Linear\&GP       & GP \\
Two-moons            & 2     & 200   & 50    & 2,500  & RF       & RF \\
FashionMNIST         & 28x28 & 5,000 & 1,000 & 500    & ResNet-18& RF \\
CellCount            & 64x64 & 2,000 & 200   & 100    & CNN      & GP \\
MELTS           & 36    & 2,000 & 200   & 100    & ANI      & GP \\ 
\bottomrule
\end{tabular}
\end{table}

\subsection{Synthetic data:}

\paragraph{Regression tasks}
Several datasets have been generated according to the following principles:
\begin{itemize}
    \item Quadratic data from a non-linear function $y = x^2$ with $x$ uniformly sampled.
    \item GP prior data is sampled from a Gaussian Process (GP) with a Matérn kernel, with $x$ uniformly sampled with smoothness of 1.5.
    \item Sinusoidal data from a non-linear function $y=\sin(10x)+x^3$ with $x$ sampled from a mixture of two Gaussians.
\end{itemize}

A total of $20,000$ repetitions of sampling a dataset of $100$ points, training the main model with $10$ samples and adaptively selecting data points to label in the stream of $90$ points have been performed using a budget constraint of $25$. For all tasks, the surrogate model is a Gaussian Process, updated online with selected points using a Matérn with smoothness parameter $\nu=1.5$. All experiments are run on a CPU (Intel i9-10885H) in $\sim$ 30 minutes each.

\paragraph{Classification tasks}

We consider the standard two-moons dataset. A total of $2,500$ repetitions of sampling a dataset of $500$ points, training the main Random Forest model with $50$ samples and adaptively selecting data points to label in the stream of $200$ points have been performed using a budget constraint of $50$. For both log-loss and accuracy estimation, the surrogate model is a Random Forest, updated online with selected points. Both experiments are run on a CPU (Intel i9-10885H) in $\sim$ 10 hours each.

\subsection{FashionMNIST}
\label{appendix:fashion}
We evaluate OAT on image classification using FashionMNIST. A total of $500$ repetitions of sampling a training dataset of $250$ points, training the main ResNet model, and adaptively selecting data points to labels in the stream of $5,000$ points have been performed using a budget constraint of $1,0000$. A small validation set of $50$ points is used during training to perform early stopping. The main model is a 1D ResNet trained with cross-entropy loss using SGD (learning rate $0.1$, momentum $0.9$, weight decay $5\times10^{-4}$) for a total of $160$ epochs and batch size of $64$. Evaluation is performed under the log-loss using a Random Forest as a surrogate model, pre-trained on the training set and incrementally updated using adaptively selected evaluation samples. Due to computational limitations, surrogate models are updated at predefined milestones during the stream: after collection of $\{5, 10, 20, 50, 80, 110, 140, 170\}$ data points.

Both experiments are run on a GPU (Nvidia A40 48GB) in $\sim$ 12 hours each. 

\begin{figure}[!h]
    \centering
    \includegraphics[width=0.99\textwidth]{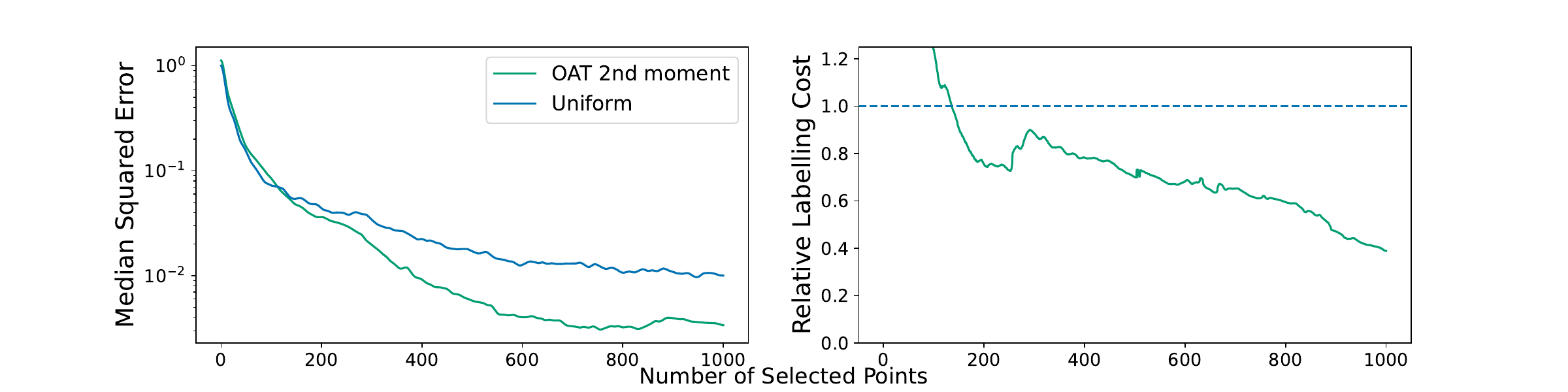}
    \caption{Online active testing on FashionMNIST. Left: Median squared error of the risk estimate (log-scale) versus number of labelled samples. Right: relative labelling cost versus uniform baseline (dashed).}
    \label{fig:FashionMNIST}
\end{figure}

\begin{figure}[!h]
    \centering
    \includegraphics[width=0.49\textwidth]{Figures/1stmometinf2ndmoment.pdf}
    \includegraphics[width=0.49\textwidth]{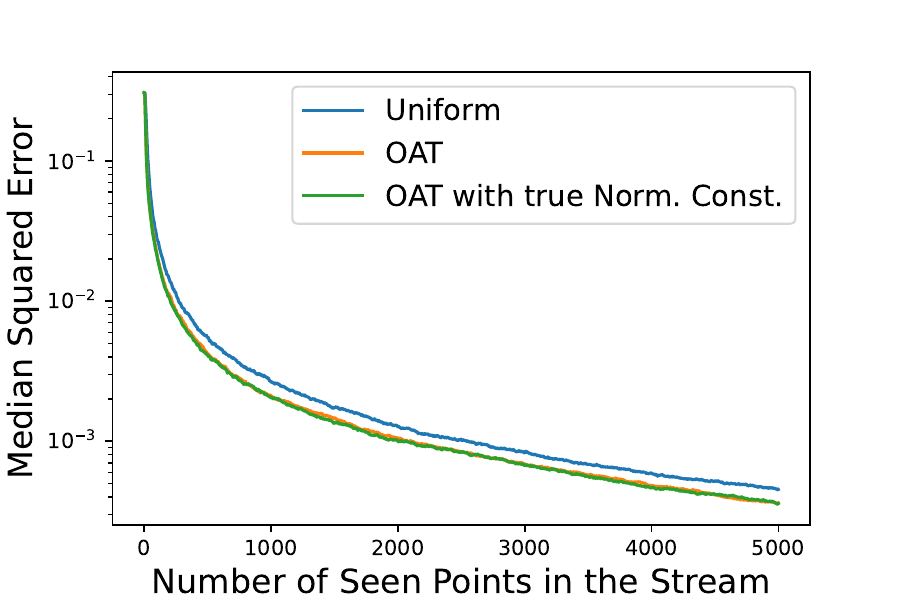}
    \caption{(Left) Demonstration of the efficiency of the second moment sampling strategy over the first-moment strategy in a scenario with an overconfident surrogate. (Right) Ablation study on the normalisation constant online estimation.}
    \label{fig:fashion2}
\end{figure}

\paragraph{Second-moment efficiency} To isolate the benefit of the second moment, we sharpen the Random Forest surrogate predictions in the FashionMNIST experiment, which may correspond to an overconfident surrogate. Sharpening does not significantly reduce the estimation of tail probabilities relevant to the squared loss, while degrading the first-moment approximation. We report the mean squared estimation error in Figure \ref{fig:fashion2} (Left). The mean squared estimation errors below show that second-moment sampling still significantly improves over uniform sampling, while first-moment sampling becomes significantly worse. At the end of the stream, second-moment sampling significantly outperforms uniform sampling (p=1.4e-24 according to a Student t-test), whereas first-moment sampling significantly underperforms it (p=1.1e-11).

\paragraph{Normalising constant ablation:} We propose an additional experiment in which we intentionally “cheat” by computing the normalisation constant using the entire stream on the FashionMNIST dataset, allowing us to isolate its impact. We report the mean squared estimation error in Figure \ref{fig:fashion2} (Right). For all selected time steps in the Figure, a Student's t-test shows no significant difference between the two estimators.

\subsection{CellCount}
\label{appendix:cellcount}
We consider a regression task on microscopy images. This dataset is synthetically generated and consists of $64\times64$ greyscale images on which between one and $200$ cells are counted. The training set of $200,000$ images is restricted to $20,000$ images, on which we train a simple CNN and evaluate this CNN with a stream of $2,000$ images with a labelling budget of $200$. We repeat the evaluation $100$ times. The main model is a small CNN trained with MSE loss for 30 epochs using Adam (learning rate $10^{-3}$). The surrogate model is a Gaussian Process trained on a low-dimensional representation obtained from the extraction of the CNN features and the reduction to 15 dimensions using Principal Component Analysis. We use a composite kernel corresponding to a constant kernel multiplied by an RBF kernel, plus a white kernel. This kernel assumes the target function is smooth and varies continuously with the input, while allowing for independent noise. Due to computational limitations, surrogate models are updated at predefined milestones during the stream: after collection of $\{5, 10, 20, 30, 40, 50, 75, 100, 130, 160, 180\}$ data points.

This experiment is run on a GPU (NVIDIA Quadro T2000 4GB) in $\sim$ 2 hours. 

\begin{figure}
    \centering
    \includegraphics[width=0.99\linewidth]{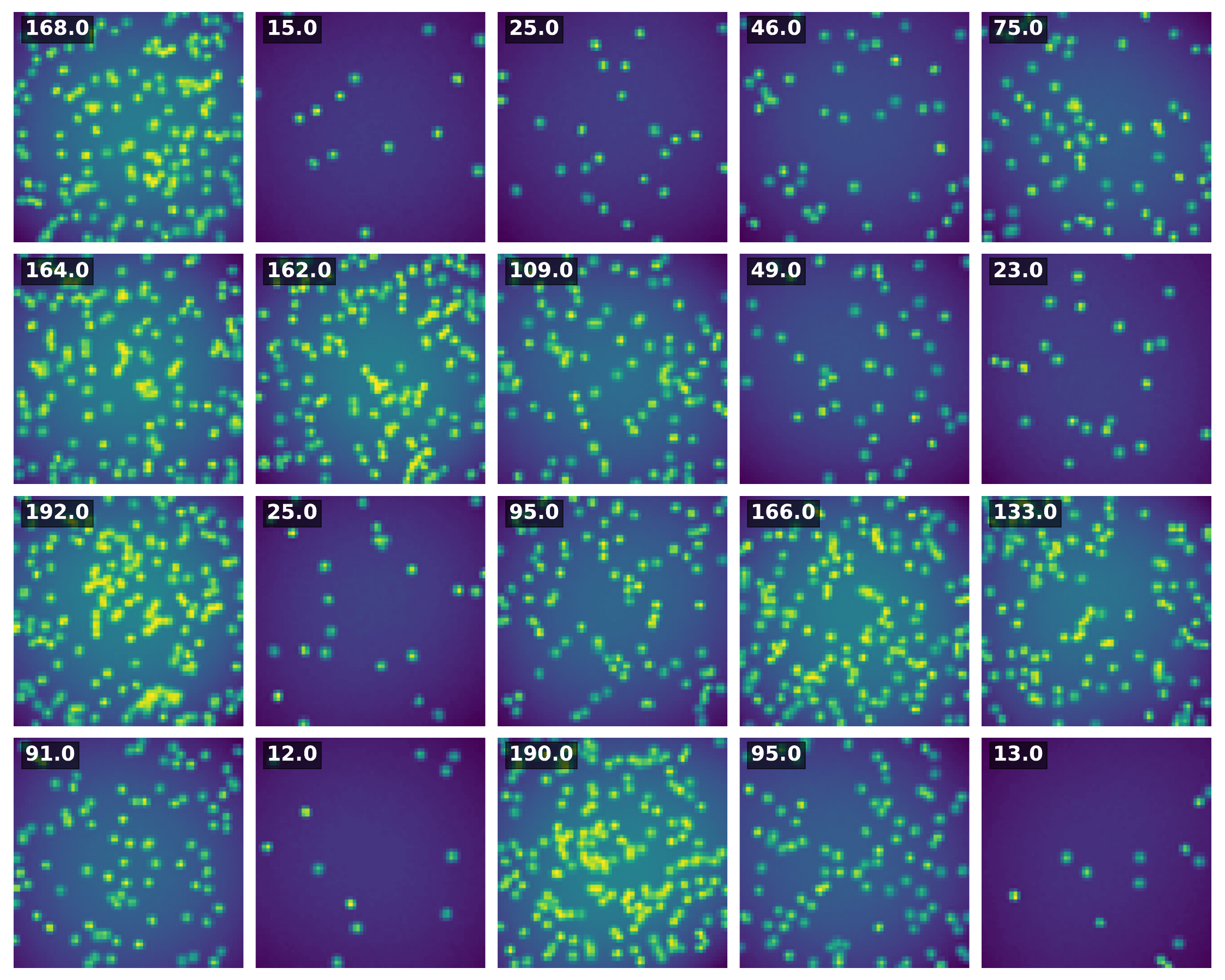}
    \caption{Example of the CellCount dataset.}
    \label{fig:cellcount_example}
\end{figure}

\paragraph{Surrogate model ablation} We compare our lightweight surrogate using latent representations with a surrogate trained directly on raw images on the CellCount dataset. The latent surrogate achieves lower estimation error while requiring approximately six times less training time. We report the mean squared estimation error in Table \ref{tab:compsurrogate}. Note that the surrogate trained on raw data is also 6 times longer to train. At the end of the stream, the raw-input surrogate is significantly worse than the one using latent representations (p=1.2e-3 according to a Student t-test).

\begin{table}[!h]
\centering
\caption{Performance Comparison across Stream Steps between a lightweight surrogate using latent representations of the model to evaluate and a surrogate using the raw input data points. Median squared error values $\times10^5$.}
\label{tab:compsurrogate}
\begin{tabular}{lcccc}
\toprule
Stream steps & 500 & 1000 & 1500 & 2000 \\ 
\midrule
Latent representation & 1.90 & 0.95 & 0.62 & 0.47 \\
Raw input            & 2.38 & 1.13 & 0.82 & 0.58 \\ 
\bottomrule
\end{tabular}
\end{table}

\subsection{Melts: molecular simulation}

We evaluate OAT on a quantum chemistry task using molecular energy prediction.  The training set is restricted to $20\%$ of the $3,408$ geometries of the fulvene molecule (consisting of 12 atoms: 6 carbon, 6 hydrogen) dataset, on which we train a TorchANI (ANI-1x) model to predict molecular energies. We evaluate this ANI model with a stream of $2,000$ data points with a labelling budget of $200$.
The main model is trained for a total of $500$ epochs using MSE loss and Adam (learning rate $10^{-3}$). 

A key challenge in this setting is that molecular geometries are represented as 3D coordinates of atoms (of dimension $3 \times N_{\text{atoms}}$, with $N_{\text{atoms}}$ the number of atoms in the molecule), which are not invariant to rotations, translations, or permutations of atoms. To address this, invariant representations are required. In our case, we leverage the atomic environment vectors (AEVs) provided by the ANI framework, which encode local atomic environments in a way that is invariant to these transformations.

The surrogate model is a Gaussian Process trained on atomic environment vectors extracted from the ANI model, averaged per molecule, resulting in a 384-dimensional representation. We also use a composite kernel corresponding to a constant kernel multiplied by an RBF kernel, plus a white kernel. This kernel assumes the target function is smooth and varies continuously with the input, while allowing for independent noise. Due to computational limitations, surrogate models are updated at predefined milestones during the stream: after collection of $\{5, 10, 20, 50, 80, 110, 140, 170\}$ data points.

This experiment was run on a GPU (NVIDIA Quadro T2000 4GB) in $\sim$ 2 hours. 

The dataset for this experiment is publicly available at the following link: \url{https://zenodo.org/records/16900694}.

\subsection{Computational library and tools}
\begin{itemize}
    \item Python \citep{van1995python}
    \item Scikit-learn \citep{pedregosa2011scikit}
    \item Numpy \citep{harris2020array}
    \item Pytorch \citep{paszke2019pytorch}
    \item Pandas \citep{mckinney2010data}
    \item TorchANI \citep{gao2020torchani}
    \item Seaborn \citep{Waskom2021}
    \item Matplotlib \citep{Hunter:2007}
\end{itemize}

\newpage
\section{Comparison to Active Risk Estimation}
\label{sec:ARE}
We propose an adaptation of Active Risk Estimation (ARE, \citealt{sawade2010active}) for online active testing, as ARE is originally designed for the pool-based setting. We first introduce ARE for the pool-based setting, then detail our online adaptation and empirically compare this version to our OAT framework. An important note is that ARE relies on a self-normalised importance sampling estimator; therefore, ARE is biased for finite samples, but it benefits from consistency guarantees and represents one of the strongest existing alternatives. However, an advantage of ARE is that it relies only on the original model to approximate $y|x$.

\subsection{Pool-based ARE and online adaptation}

In this subsection, we consider the pool-based setting. After selecting $M$ data points according to the sampling policy $\beta$, ARE is based on a self-normalised importance sampling estimator given by:
\begin{equation}
    \mathcal{R}_{M}^{ARE}(\theta)=\frac{1}{\sum_{i=1}^M \frac{1}{\beta(x_i)}}\sum_{i=1}^M \frac{1}{\beta(x_i)}L(\theta;x_i,y_i). 
\end{equation}
This estimator is not unbiased but benefits from consistency when sampling with replacement is allowed. \citet{sawade2010active} derive an optimal sampling strategy in terms of  deviation from the true $\mathcal{R}(\theta)$:
$$\beta(x)\propto \sqrt{\int\left[L(\theta;x,y)-\mathcal{R}(\theta)\right]^2p(y|x)dy}.$$
The true risk is the unknown quantity to estimate during active testing; it is not accessible and should be approximated. They do so by computing the expected risk according to the model output distribution $p_\theta$ over the entire pool $\mathcal{D}_{pool}$:$\hat{\mathcal{R}}(\theta)=\frac{1}{M}\sum_{\mathcal{D}_{pool}}\sum_{y\in\mathcal{Y}}L(\theta;x,y)p_\theta(y|x)$.

\paragraph{Online adaptation of ARE}
We now consider the setting described in Section \ref{sec:setting} and propose a self-normalised importance sampling estimator at a fixed horizon $T$:
\begin{equation}
    \mathcal{R}_{T}^{ARE}(\theta)=\frac{1}{\sum_{t=1}^T \frac{r_t}{\beta(x_t)}}\sum_{t=1}^T \frac{r_t}{\beta(x_t)}L(\theta;x_t,y_t). 
\end{equation}
Note that ARE is a consistent estimator in the pool-based setting when sampling with replacement, which is not possible in our online setting.

Finally, the expected risk according to the model output distribution $p_\theta$ cannot be computed over the entire stream; therefore, it is updated online when new data points arrive in the same fashion as the normalising constant of OAT's sampling strategy.

\subsection{Online setting: comparison between OAT and ARE}
\begin{figure}[!h]
    \centering
    \includegraphics[width=0.99\textwidth]{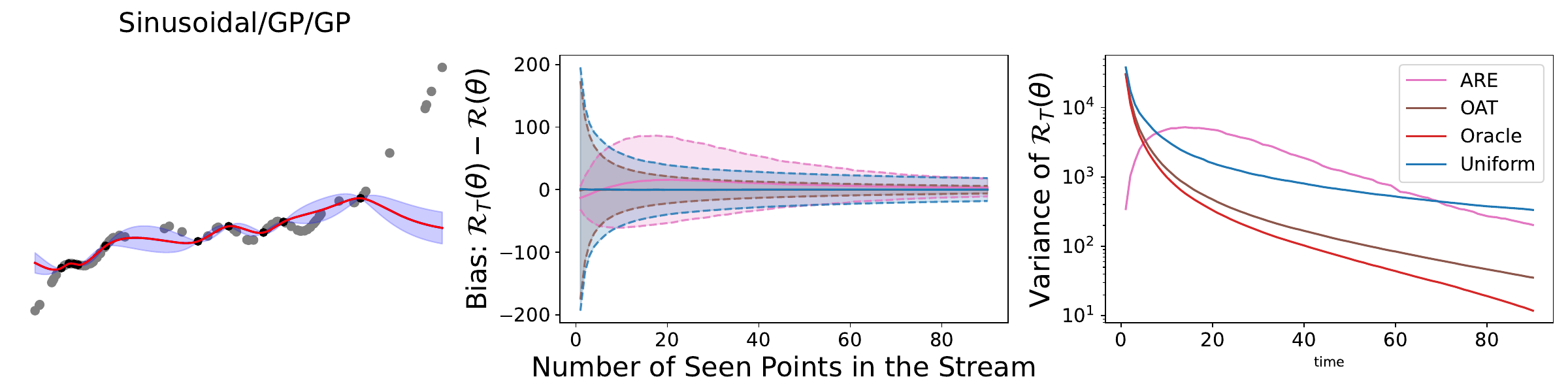}
    \caption{Online active testing on the Sinusoidal dataset compared to Active Risk Estimation \citep{sawade2010active}. Left: data distribution and model to evaluate.  Bias (middle) and variance (right) of the risk estimation with respect to the number of seen points in the data stream for the MSE under different sampling strategies.}
    \label{fig:ARE}
\end{figure}
We propose to compare the online version of ARE and OAT on the sinusoidal dataset of Section \ref{sec:exp} in a stream of 100 points and a budget of 10 samples, with 10,000 repetitions. ARE does not require surrogate models, so we decided to compare it with the non-adaptive OAT with second moment, using the model to evaluate as a surrogate. We report in Figure \ref{fig:ARE} the data distribution, the bias and the variance of the risk estimation for each method. We observe a bias for the ARE method at the beginning of the stream, while OAT is unbiased. ARE struggles to improve over uniform sampling in terms of variance, while OAT is always a lower-variance estimator. In terms of mean squared estimation error after seeing the entire stream, OAT significantly outperforms ARE at the end of the stream according to a Student's t-test  (p=6.3e-63).

\section{Societal impact of the present research}
\label{appendix:societal_impact}

As stated in the introduction, online active testing finds application in the continuous evaluation of embedded and continuously deployed systems such as autonomous vehicles and computer-aided diagnosis models. These systems operate in dynamic environments where data distributions evolve over time. Reliable and sample-efficient performance estimation can help detect model degradation or distribution shifts, thereby improving safety, reliability, and trustworthiness. In high-stakes applications, earlier detection of failures may reduce risks and potentially save lives.

In scientific domains, active learning is increasingly used, yet evaluation under limited labelling budgets remains challenging \citep{bispo2025melts}. By enabling more reliable model evaluation, OAT can help these practitioners to better evaluate their models and accelerate scientific discovery with societal impact (negative or positive).

\newpage
\section*{NeurIPS Paper Checklist}

\begin{enumerate}

\item {\bf Claims}
    \item[] Question: Do the main claims made in the abstract and introduction accurately reflect the paper's contributions and scope?
    \item[] Answer: \answerYes{} 
    \item[] Justification: The abstract and introduction clearly state the paper’s contributions and scope, and these claims are directly supported by the theoretical analysis in Sections \ref{sec:theory} and \ref{sec:opt_strat} and empirical results presented in Section \ref{sec:exp}.

\item {\bf Limitations}
    \item[] Question: Does the paper discuss the limitations of the work performed by the authors?
    \item[] Answer: \answerYes{}{} 
    \item[] Justification: The paper includes a dedicated discussion of limitations in Section \ref{sec:conclusion}, covering assumptions and results of the experiments compared to theoretical theorems, as well as sensitivity to the choice of the surrogate model and data accessibility.

\item {\bf Theory assumptions and proofs}
    \item[] Question: For each theoretical result, does the paper provide the full set of assumptions and a complete (and correct) proof?
    \item[] Answer: \answerYes{}{} 
    \item[] Justification: All theoretical results are stated with explicit assumptions, and complete proofs are provided in the appendix.

    \item {\bf Experimental result reproducibility}
    \item[] Question: Does the paper fully disclose all the information needed to reproduce the main experimental results of the paper to the extent that it affects the main claims and/or conclusions of the paper (regardless of whether the code and data are provided or not)?
    \item[] Answer: \answerYes{}{} 
    \item[] Justification: The paper provides a detailed description of datasets, preprocessing, model architectures, training procedures, and evaluation protocols sufficient to reproduce the main results in Section \ref{appendix:exp_details}. The code is also available in the supplementary materials.

\item {\bf Open access to data and code}
    \item[] Question: Does the paper provide open access to the data and code, with sufficient instructions to faithfully reproduce the main experimental results, as described in supplemental material?
    \item[] Answer: \answerYes{} 
    \item[] Justification: All data used in the experimental part is open access. We provide the code in the supplementary materials.

\item {\bf Experimental setting/details}
    \item[] Question: Does the paper specify all the training and test details (e.g., data splits, hyperparameters, how they were chosen, type of optimizer) necessary to understand the results?
    \item[] Answer: \answerYes{} 
    \item[] Justification: All relevant experimental details, including data splits, hyperparameters, optimiser settings, and model configurations, are specified in Appendix \ref{appendix:exp_details}.

\item {\bf Experiment statistical significance}
    \item[] Question: Does the paper report error bars suitably and correctly defined or other appropriate information about the statistical significance of the experiments?
    \item[] Answer: \answerYes{} 
    \item[] Justification: Results are reported over multiple runs with different random seeds, and we include mean and standard deviation (error bars) to reflect variability due to initialisation and data sampling (see Section \ref{sec:exp}).

\item {\bf Experiments compute resources}
    \item[] Question: For each experiment, does the paper provide sufficient information on the computer resources (type of compute workers, memory, time of execution) needed to reproduce the experiments?
    \item[] Answer: \answerYes{} 
    \item[] Justification: The paper specifies the hardware used (GPU/CPU type) and training time per experiment in Appendix \ref{appendix:exp_details}.
    
\item {\bf Code of ethics}
    \item[] Question: Does the research conducted in the paper conform, in every respect, with the NeurIPS Code of Ethics \url{https://neurips.cc/public/EthicsGuidelines}?
    \item[] Answer: \answerYes{} 
    \item[] Justification: The research adheres to the NeurIPS Code of Ethics.

\item {\bf Broader impacts}
    \item[] Question: Does the paper discuss both potential positive societal impacts and negative societal impacts of the work performed?
    \item[] Answer: \answerYes{} 
    \item[] Justification: Societal impact of the present work has been discussed in Section \ref{appendix:societal_impact} of the Appendix. Being suited for the evaluation of deployed systems such as autonomous vehicles, OAT has a potentially positive societal impact in terms of improving the safety, reliability, and trustworthiness of these systems.
    
\item {\bf Safeguards}
    \item[] Question: Does the paper describe safeguards that have been put in place for responsible release of data or models that have a high risk for misuse (e.g., pre-trained language models, image generators, or scraped datasets)?
    \item[] Answer: \answerNA{} 
    \item[] Justification: The work does not involve releasing high-risk models or sensitive datasets, and therefore, no specific safeguards are required.

\item {\bf Licenses for existing assets}
    \item[] Question: Are the creators or original owners of assets (e.g., code, data, models), used in the paper, properly credited and are the license and terms of use explicitly mentioned and properly respected?
    \item[] Answer: \answerYes{} 
    \item[] Justification: All datasets, codebases, and models used are properly cited, and their licenses and terms of use are respected.

\item {\bf New assets}
    \item[] Question: Are new assets introduced in the paper well documented and is the documentation provided alongside the assets?
    \item[] Answer: \answerNA{} 
    \item[] Justification: The paper does not introduce new datasets or publicly released models requiring additional documentation.

\item {\bf Crowdsourcing and research with human subjects}
    \item[] Question: For crowdsourcing experiments and research with human subjects, does the paper include the full text of instructions given to participants and screenshots, if applicable, as well as details about compensation (if any)? 
    \item[] Answer: \answerNA{} 
    \item[] Justification: The study does not involve human subjects or crowdsourced data.

\item {\bf Institutional review board (IRB) approvals or equivalent for research with human subjects}
    \item[] Question: Does the paper describe potential risks incurred by study participants, whether such risks were disclosed to the subjects, and whether Institutional Review Board (IRB) approvals (or an equivalent approval/review based on the requirements of your country or institution) were obtained?
    \item[] Answer: \answerNA{} 
    \item[] Justification: The research does not involve human subjects.

\item {\bf Declaration of LLM usage}
    \item[] Question: Does the paper describe the usage of LLMs if it is an important, original, or non-standard component of the core methods in this research? Note that if the LLM is used only for writing, editing, or formatting purposes and does \emph{not} impact the core methodology, scientific rigor, or originality of the research, declaration is not required.
    \item[] Answer: \answerNA{} 
    \item[] Justification: LLMs are not used as part of the core methodology of this work.

\end{enumerate}

\end{document}